\documentclass[11pt]{article}

\usepackage[final]{acl}

\usepackage{times}
\usepackage{latexsym}

\usepackage[T1]{fontenc}

\usepackage[utf8]{inputenc}

\usepackage{microtype}

\usepackage{inconsolata}

\usepackage{graphicx}
\usepackage{amssymb}
\usepackage{amsmath}
\usepackage[T1]{fontenc}    
\usepackage{booktabs}
\usepackage{nicefrac}
\usepackage{microtype}
\usepackage{xcolor}
\usepackage{multirow}
\usepackage{enumitem}
\usepackage{diagbox}
\usepackage{color, colortbl}
\usepackage{makecell}
\usepackage{tcolorbox}
\usepackage{wrapfig}
\usepackage{pifont}
\usepackage{fontawesome5}
\usepackage{float}
\usepackage{hyperref}       
\usepackage{url}
\usepackage{etoc}
\usepackage{subcaption}
\usepackage{tabularx}
\usepackage{multirow}

\definecolor{TABLE_TITLE}{RGB}{222,226,230}
\definecolor{TABLE_NATURE}{RGB}{234, 228, 240}
\definecolor{TABLE_CLA}{RGB}{233, 241, 249}
\definecolor{TABLE_REGRE}{RGB}{227, 238, 225}

\title{GROVE: Guiding Diverse Exploration for Autonomous \\ Scientific Problem Solving}

\author{
  \textbf{Ziyang Cheng\textsuperscript{1, 2}},
  \textbf{Fan Zhang\textsuperscript{2\,$\ddagger$}},
  \textbf{Zijing Liu\textsuperscript{2}},
  \textbf{Hao Wang\textsuperscript{2, 3}}, \\
  \textbf{Hong Cheng\textsuperscript{1\,$\ddagger$}},
  \textbf{Jeffrey Xu Yu\textsuperscript{4\,$\ddagger$}},
  \textbf{Yu Li\textsuperscript{2}}
\\[6pt]
  \textsuperscript{1}~The Chinese University of Hong Kong 
  \textsuperscript{2}~International Digital Economy Academy (IDEA) \\
  \textsuperscript{3}~City University of Hong Kong \\
  \textsuperscript{4}~The Hong Kong University of Science and Technology (Guangzhou) \\
  \texttt{zycheng@link.cuhk.edu.hk}, \texttt{zhangfan@idea.edu.cn} \\
  \texttt{hcheng@se.cuhk.edu.hk}, \texttt{jeffreyxuyu@hkust-gz.edu.cn}
}

\begin{document}
\maketitle
{\renewcommand{\thefootnote}{}\footnotetext{\textsuperscript{$\ddagger$}Corresponding authors.}}
\begin{abstract}
Autonomous research agents solve complex scientific tasks through iterative exploration to identify effective task-specific optimization strategies. However, despite structuring the research process via orchestration mechanisms such as tree expansion or parallel execution, existing systems still under-explore in practice due to limited initial coverage and premature convergence toward similar solutions. Consequently, we propose \textbf{GROVE}, a three-stage autonomous framework that broadens initial direction coverage and sustains diverse exploration toward deep optimization. Specifically, GROVE first performs exclusive sampling across orthogonal dimensions to construct an exploration space, then progressively screens candidates in synchronized steps with feedback-driven replenishment, and finally refines selected finalists through collaborating agents. Experiments show that GROVE outperforms same-backbone autonomous research frameworks on 18 of 22 TDC-ADMET tasks and achieves a 46.4\% higher median relative gain over the strongest research framework on 10 NatureBench Lite tasks, demonstrating strong optimization capabilities across diverse domains. Code is available at \href{https://github.com/Misaka-N/GROVE}{this link}.
\end{abstract}

\section{Introduction}
With advances in large language models~(LLMs) for tool use, code generation, and long-horizon execution, autonomous research agents~\citep{novikov2025alphaevolve, yamada2025ai} can increasingly tackle diverse tasks across model training~\citep{karpathy2026autoresearch}, algorithm design~\citep{ouyang2025kernelbench}, and especially scientific problem solving~\citep{wang2026naturebench} such as ADMET molecular property prediction~\citep{huang2021therapeutics, zhou2026admet}. By coupling hypothesis generation, implementation, and experimental feedback into a closed loop, these agents are expected to iteratively formulate candidate directions, prune weak options, and converge on effective solutions under a fixed budget.

\begin{figure}[!t]
    \centering
    \includegraphics[width=\linewidth]{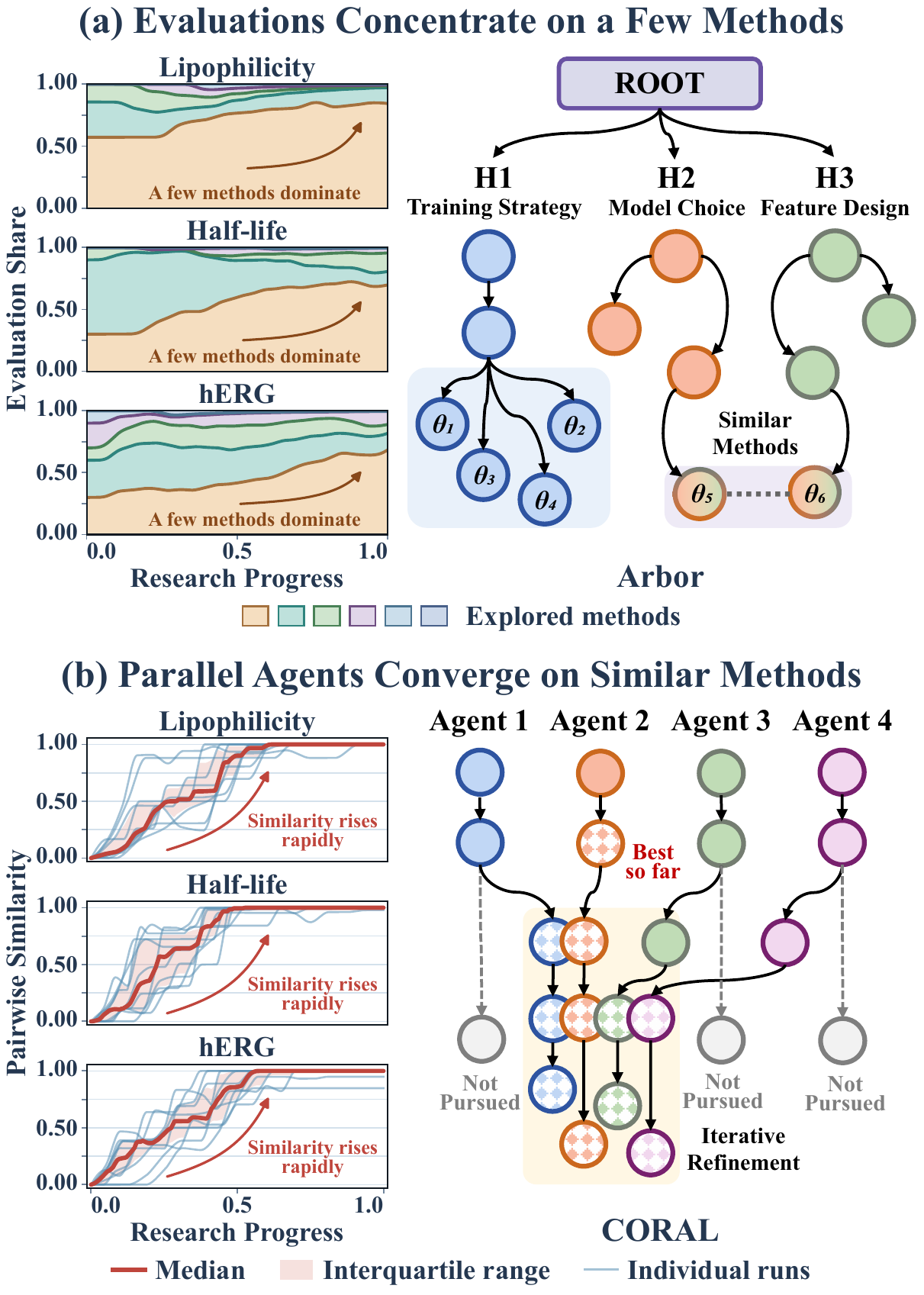}
    \caption{Experiments on three ADMET datasets over 10 independent runs. \textbf{(a)} \textbf{Left}: Method evaluation proportions concentrate on a few choices. \textbf{Right}: Tree-search illustration via Arbor. \textbf{(b)} \textbf{Left}: Pairwise method similarity among parallel agents rapidly converges. \textbf{Right}: Parallel search illustration via CORAL. More details are in Appendix~\ref{app:pilot-arbor}--\ref{app:pilot-coral}.}
    \label{fig:intro_phenomenon}
\end{figure}

Crucially, the effectiveness of this iterative loop lies in exploration, where an agent traverses a broad space of hypotheses or methods rather than converging prematurely on narrow local refinements~\citep{tang2026ai, pu2025piflow}. To support this, recent work structures the research process primarily via tree search or parallel multi-agent collaboration. For instance, Arbor~\citep{jin2026toward} organizes hypotheses and implementations into an expanding tree across research branches, whereas CORAL~\citep{qu2026coral} coordinates asynchronous agents with shared persistent memory to explore multiple directions in parallel.

However, in practice these opportunities do not automatically convert into experimental exploration or broad coverage of the research space. As shown in Figure~\ref{fig:intro_phenomenon}, in Arbor, as the research progresses and the search tree continues to grow, newly added experiments tend to concentrate around certain methods, as nodes often cluster within a few dominant branches, while implementations across different branches may gradually converge toward similar designs. Similarly, in CORAL, once a particular direction demonstrates potential progress, other agents tend to gravitate toward that trajectory, turning initially parallel exploration into iterative refinement around a shared approach. 

\begin{figure}[!t]
    \centering
    \includegraphics[width=\linewidth]{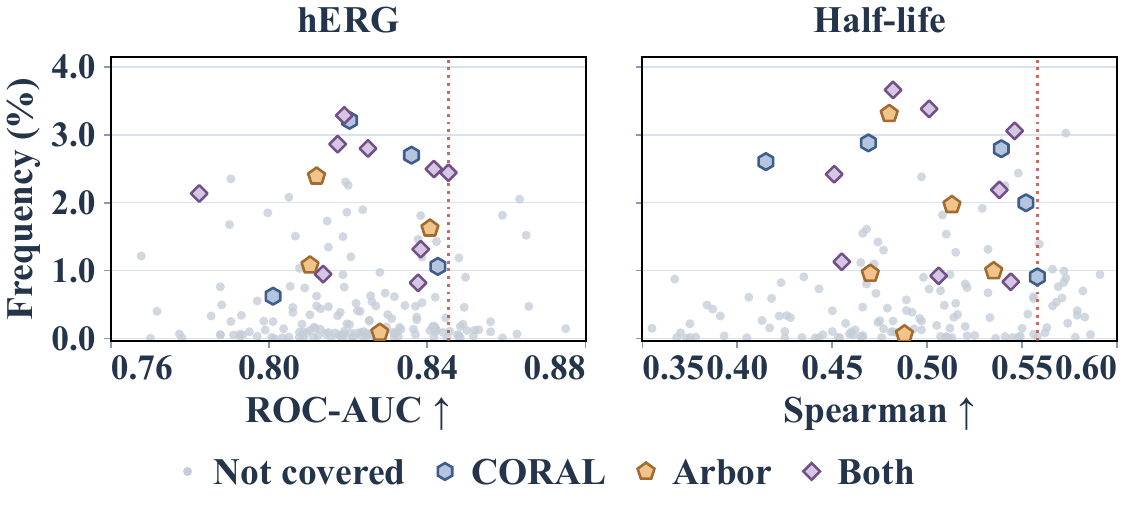}
    \caption{Normalized method proposal frequency versus reference performance under identical budgets. Points denote distinct methods from repeated rollouts, colored by whether CORAL or Arbor covered them across 10 runs. Red dashed lines mark the best reference score among covered methods. Details are in Appendix~\ref{app:pilot-distribution}.}
    \label{fig:method_weight}
\end{figure}

This discrepancy arises from two limitations in how agents realize structural exploration. \textbf{(1)~Limited initial coverage}. Initial proposals tend to favor familiar, commonly used methods~\citep{antoniades2026heuresis} that may poorly fit the target task, leaving effective alternatives outside the initial research space. \textbf{(2)~Convergence during execution}. As research proceeds, a few initial directions yield runnable code and empirical feedback ahead of others~\citep{sakarvadia2026initialization, zhong2026automating}. This asymmetric evidence accumulation draws experimental effort toward established paths, turning broader exploration into repeated local refinement. As shown in Figure~\ref{fig:method_weight}, Arbor and CORAL cover high-frequency methods yet miss low-frequency candidates that can match or surpass them. Consequently, it is necessary to rethink how candidate spaces are constructed and how experimental effort is allocated across competing directions.

To address this, we propose \textbf{GROVE}, a three-stage autonomous optimization framework. First, to overcome limited initial coverage, \textit{Exploration Space Construction} performs exclusive sampling across orthogonal dimensions to uncover low-frequency mechanisms and clusters valid combinations into diverse method groups. Second, to counter premature convergence from asymmetric early feedback, \textit{Progressive Screening} evaluates candidates in synchronized steps across intra- and inter-group stages, selectively freezing, continuing, or pruning methods while dynamically replenishing new ones from empirical feedback. Finally, to enable cross-direction synergy, \textit{Collaborative Refinement} seeds collaboration agents from the screened finalists to complete optimization via shared insights while preserving their distinct mechanisms. 
In general, our main contributions are as follows:
\begin{itemize}[leftmargin=*, itemsep=1pt, topsep=2pt, parsep=0pt]
    \item We empirically identify limited initial coverage and execution-time convergence as two key limitations in existing autonomous research systems, which constrain exploration breadth and trap agents in suboptimal local optima.
    \item We propose GROVE, a three-stage framework integrating exploration space construction, progressive screening, and collaborative refinement to broaden initial direction coverage and sustain diverse exploration toward deep optimization.
    \item Experiments show that GROVE outperforms same-backbone autonomous research methods on 18 of 22 TDC-ADMET tasks, with a 46.4\% higher median relative gain over the strongest framework on 10 NatureBench Lite tasks.

\end{itemize}

\begin{figure*}[!t]
    \centering
    \includegraphics[width=\linewidth]{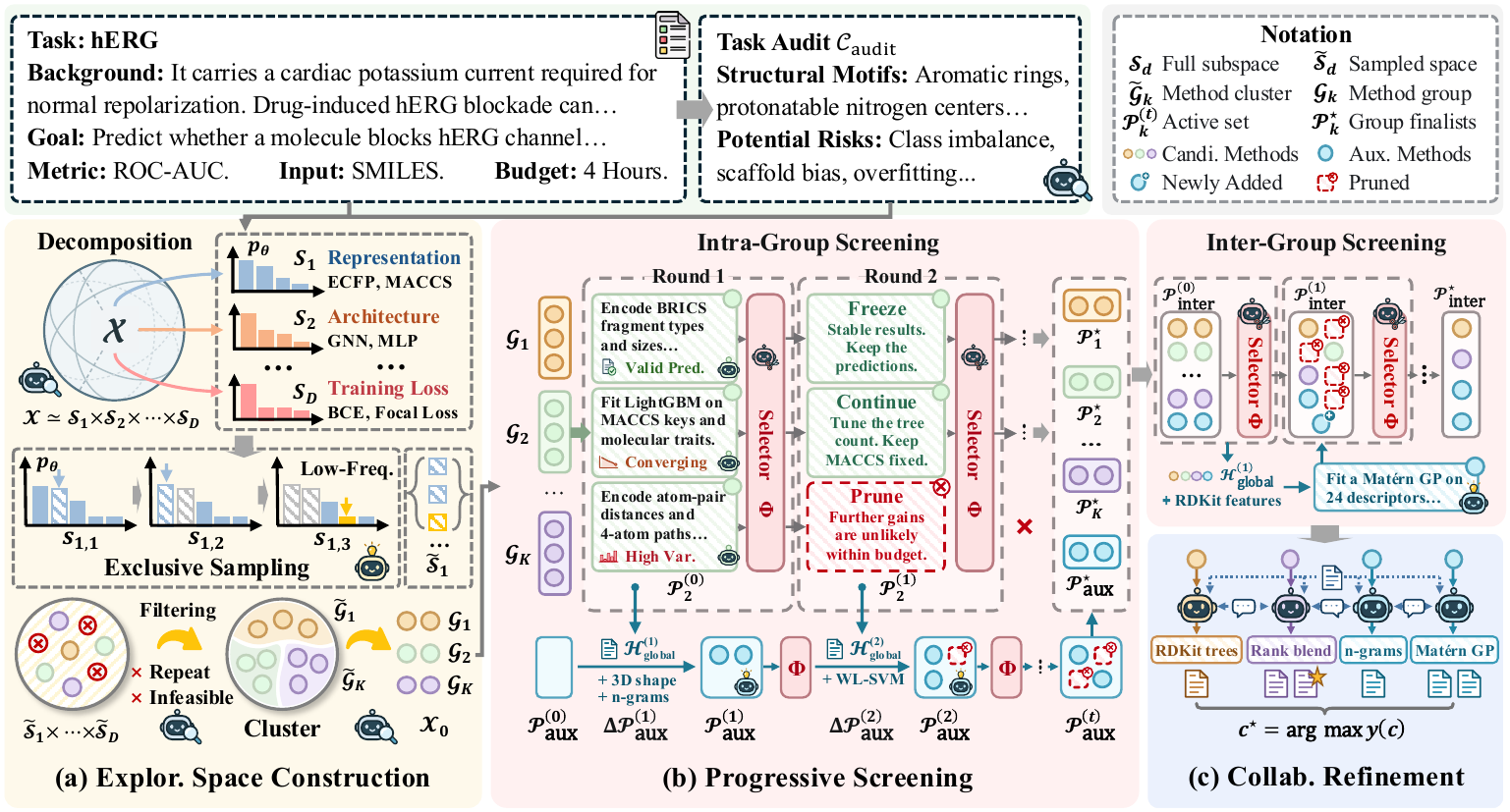}
    \caption{Overview of GROVE. Given an optimization task, GROVE generates a task audit $\mathcal{C}_{\text{audit}}$ and proceeds in three stages:
\textbf{(a) Exploration Space Construction} decomposes the search space into orthogonal subspaces for exclusive sampling, filtering and clustering combinations into method groups $\{\mathcal{G}_k\}$.
\textbf{(b) Progressive Screening} uses selector $\Phi$ to freeze, continue, or prune candidates intra- and inter-group while replenishing auxiliary methods $\mathcal{P}_{\text{aux}}$ via feedback $\mathcal{H}_{\text{global}}$.
\textbf{(c) Collaborative Refinement} seeds parallel agents from finalists $\mathcal{P}_{\text{inter}}^{\star}$ to share insights and refine solutions while preserving core mechanisms.}
    \label{fig:method}
\end{figure*}

\section{Related Work}

\subsection{Autonomous Research Systems}
While end-to-end systems automate workflows from ideation to manuscript drafting~\citep{yamada2025ai, lyu2026evoscientist, xu2026nanoresearch, yang2026aris, li2026argus}, we focus on \emph{autonomous optimization}: iteratively generating and evaluating candidates under defined environments and metrics to maximize performance. Early paradigms use LLMs as mutation operators in evolutionary loops~\citep{romera2024mathematical, novikov2025alphaevolve}, whereas subsequent frameworks delegate planning, execution, and reflection to autonomous agents via hierarchical coordination~\citep{chen2026toward}, feedback-driven training~\citep{yang2026frontis}, or evolving domain knowledge~\citep{zhang2026aibuildai, zhou2026admet}, alongside predictive world models or proxy evaluators to accelerate evaluation~\citep{liu2026janus, agarwal2026duodiscover}. As execution reliability matures, efficiently exploring diverse, stronger solutions remains a central challenge that we address.

\subsection{Exploration in Autonomous Research}
Autonomous systems organize exploration via tree search or parallel execution typically. Arbor~\citep{jin2026toward} expands a hypothesis-code tree, which ARTS~\citep{juneja2026learning} extends with trajectory analysis and verbalized sampling; CORAL~\citep{qu2026coral} runs asynchronous parallel agents with shared memory, regulated in Coral Discovery~\citep{ren2026coral} via direction boards and agent caps. Yet scaling search trees or parallel trajectories alone still suffers from narrow initialization and premature convergence~\citep{antoniades2026heuresis}.

These bottlenecks stem from prior biases and contextual inertia, motivating behavioral interventions: \citet{sakarvadia2026initialization} broaden initialization via upfront parallel sampling, and Fork-and-Flush~\citep{cai2026fork} periodically forks and resets context to break path dependence, though both still rely on unguided probabilistic sampling to escape local optima. Meanwhile, LDM~\citep{yu2026large} couples Bayesian optimization with LLMs, yet its adaptive parameterization alone cannot ensure cross-family exploration. In contrast, GROVE explicitly structures the initial space and coordinates progressive screening with collaborative refinement across an open implementation space, achieving both broad coverage and deep optimization.

\section{Preliminaries}

\noindent\textbf{Autonomous Optimization Task.}
We define an autonomous optimization task as $\mathcal{T} = (x, \mathcal{W}, \mathcal{E}, B)$, with task description $x$, workspace $\mathcal{W}$ containing data and execution environments, accessible evaluator $\mathcal{E}$, and total budget $B$. Within budget $B$, an agent iteratively develops executable solutions $c \in \mathcal{C}$ and queries $\mathcal{E}(c) = (y(c), f(c))$ for an observable score $y(c)$ and auxiliary feedback $f(c)$ such as execution logs. Without loss of generality, assuming higher $y$ indicates better performance, the objective is to return $\hat{c} \in \mathcal{C}_B$ from the evaluated set $\mathcal{C}_B \subseteq \mathcal{C}$ maximizing $y(\hat{c})$.

\section{Methodology}

\subsection{Exploration Space Construction}

When designing initial exploration directions, agents tend to favor familiar, commonly used baselines~\citep{antoniades2026heuresis}. Consequently, GROVE expands proposals via factorized sampling, and then consolidates them through clustered recombination into a compact, diverse initial space.

\noindent\textbf{Factorized Sampling.}
In practical research tasks, specifying a candidate exploration direction typically requires jointly defining multiple dimensions, such as representation formulation, model architecture, and training paradigm, rather than a single standalone mechanism. Inspired by~\citet{wong2026simplestrat}, GROVE avoids sampling complete candidates directly from the exploration space $\mathcal{X}$, and instead decouples $\mathcal{X}$ into $D$ orthogonal subspaces:
\begin{align}
    \mathcal{X} \simeq \mathcal{S}_1 \times \mathcal{S}_2 \times \dots \times \mathcal{S}_D,
\end{align}
where each $\mathcal{S}_d$ is restricted to a single dimension. 

Within each subspace $\mathcal{S}_d$, GROVE adopts exclusive rollouts. Specifically, an agent first inspects the task to synthesize a diagnostic context $\mathcal{C}_{\text{audit}}$ summarizing environments, operational constraints, and potential optimization bottlenecks. Then conditioned on $\mathcal{C}_{\text{audit}}$, a rollout sequentially samples $m$ exclusive candidates:
\begin{align}
    s_{d,j} \sim p_\theta\!\left(\,\cdot \;\middle\vert\; \mathcal{C}_{\text{audit}},\, \mathcal{S}_d \setminus \mathcal{M}(s_{d,1:j-1})\right),
\end{align}
where $j = 1, \dots, m$ indexes the $m$ sequential sampling steps, $p_\theta$ is the backbone proposal distribution, and $\mathcal{M}(s_{d,1:j-1}) \subset \mathcal{S}_d$ denotes the subspace region sharing the same core mechanism with any previously sampled candidate in $s_{d,1:j-1}$, with $\mathcal{M}(\emptyset) = \emptyset$. Progressively excluding $\mathcal{M}(s_{d,1:j-1})$ from the sampling space depletes dominant high-prior methods and shifts subsequent sampling steps toward lower-frequency tail mechanisms, which span a much broader space. Consequently, GROVE executes $R$ independent exclusive rollouts in parallel, allowing them to diverge across this tail distribution to form an expanded subspace pool:
\begin{align}
    \widetilde{\mathcal{S}}_d = \bigcup_{r=1}^{R} \{s_{d,1}^{(r)}, \dots, s_{d,m}^{(r)}\}.
\end{align}
\noindent\textbf{Clustered Recombination.}
Given the expanded subspace pools $\{\widetilde{\mathcal{S}}_d\}_{d=1}^D$, their product $\widetilde{\mathcal{S}}_1 \times \dots \times \widetilde{\mathcal{S}}_D$ spans a substantially broader combinatorial space than direct sampling. Conditioned on $\mathcal{C}_{\text{audit}}$, GROVE first consolidates synonymous component variants across rollouts and filters out invalid cross-subspace pairings based on compatibility, environmental feasibility, and task constraints, yielding a feasible recombined pool $\widetilde{\mathcal{X}} \subset \widetilde{\mathcal{S}}_1 \times \dots \times \widetilde{\mathcal{S}}_D$, where each candidate $\mathbf{s} = (s_1, \dots, s_D) \in \widetilde{\mathcal{X}}$ is a complete cross-subspace mechanism combination.

Since exhaustively evaluating $\widetilde{\mathcal{X}}$ is intractable under finite budgets, GROVE partitions $\widetilde{\mathcal{X}}$ into $K$ disjoint semantic clusters and selects $N$ representative candidates per cluster to construct the initial exploration space $\mathcal{X}_0$:
\begin{equation}
\begin{aligned}
    \{\widetilde{\mathcal{G}}_1, \dots, \widetilde{\mathcal{G}}_K\} &\sim p_\theta(\,\cdot \mid \mathcal{C}_{\text{audit}}, \widetilde{\mathcal{X}}), \\
    \mathcal{X}_0 = \bigcup_{k=1}^{K} \mathcal{G}_k \;\;\text{with}&\;\; \mathcal{G}_k \subset \widetilde{\mathcal{G}}_k, \; |\mathcal{G}_k| = N,
\end{aligned}
\end{equation}
where each cluster $\widetilde{\mathcal{G}}_k$ centers on a distinct exploration direction, and its subset $\mathcal{G}_k$ selects diverse combinations $\mathbf{s} \in \widetilde{\mathcal{G}}_k$ aimed at that same objective to support direct within-group comparison.

\subsection{Progressive Screening}
Easily implemented baselines may yield early feedback first and bias global queues toward premature local refinement ~\cite{sakarvadia2026initialization,zhong2026automating}. Consequently, GROVE employs progressive screening to grant each candidate an optimization opportunity while gradually pruning weak candidates to avoid redundant cost.

\noindent\textbf{Intra- and Inter-Group Screening.}
GROVE couples intra- and inter-group screening to identify representative methods within each direction while enabling cross-direction comparison to avoid collapsing into locally optimal directions. In general, screening proceeds as an iterative step-wise optimization process over an initialized active candidate set $\mathcal{P}^{(0)}$. At round $t$, each scheduled candidate $\mathbf{s} \in \mathcal{P}^{(t-1)}$ undergoes a single bounded step of implementation, bug fixing, or configuration update within its assigned mechanism combination. Conditioned on the execution status and performance trajectory, a screening selector $\Phi$ prunes underperforming candidates to yield the updated active set $\mathcal{P}^{(t)}$, advancing iteratively until converging to a set $\mathcal{P}^{\star}$ under target quota $|\mathcal{P}^{\star}| = q$.

Under this unified process, the two stages differ in the scope and multiplicity of their active sets. Starting from the initial exploration space $\mathcal{X}_0 = \bigcup_{k=1}^{K} \mathcal{G}_k$, the \emph{intra-group stage} maintains $K$ independent active sets in parallel by initializing $\mathcal{P}_k^{(0)} = \mathcal{G}_k$, advancing each under quota $q_{\text{intra}} < N$ to obtain direction-specific representatives $\{\mathcal{P}_k^{\star}\}_{k=1}^{K}$. Once all $K$ active sets converge, the \emph{inter-group stage} consolidates these representatives into a single cross-direction active set $\mathcal{P}_{\text{inter}}^{(0)} = \bigcup_{k=1}^{K} \mathcal{P}_k^{\star}$, applying the same progressive process under quota $q_{\text{inter}} < |\mathcal{P}_{\text{inter}}^{(0)}|$ to select the globally competitive set $\mathcal{P}_{\text{inter}}^{\star}$:
\begin{equation}
\label{eq: pipeline}
    \{\mathcal{G}_k\}_{k=1}^{K} \;\xrightarrow[\;q_{\text{intra}}\;]{\;\Phi\;}\; \bigcup_{k=1}^{K} \mathcal{P}_k^{\star} \;\xrightarrow[\;q_{\text{inter}}\;]{\;\Phi\;}\; \mathcal{P}_{\text{inter}}^{\star}.
\end{equation}

\noindent\textbf{Screening Protocol.}
To prevent implementation progress disparities across diverse mechanisms $\mathbf{s}$, GROVE discretizes iterative exploration into synchronized execution steps, defining each step as a single code-generation and execution cycle under a bounded per-step runtime budget. Within a single step, the agent performs one minimal planning and modification pass over the workspace to produce an updated solution $c \in \mathcal{C}$, its evaluation outcome $\mathcal{E}(c) = (y(c), f(c))$, and the corresponding step trace $h$. Rather than screening solely by scalar scores $y(c)$, following~\citet{juneja2026learning}, GROVE conditions $\Phi$ jointly on the accumulated history $\mathcal{H}^{(t)}= \mathcal{H}^{(t-1)} \cup \{(h, \mathcal{E}(c))\}$ and current workspaces $\mathcal{W}^{(t)}$ to update the active set:
\begin{equation}
\begin{aligned}
    \mathcal{P}^{(t)} &= \mathcal{P}^{(t-1)} \setminus \mathcal{P}_{-}^{(t)}, \\
    \mathcal{P}_{-}^{(t)} &\sim \Phi\!\left(\mathcal{P}^{(t-1)},\, \mathcal{W}^{(t)},\, \mathcal{H}^{(t)},\, q\right).
\end{aligned}
\end{equation}
Here, $(\mathcal{P}^{(t)}, q)$ instantiates $(\mathcal{P}_k^{(t)}, q_{\text{intra}})$ or $(\mathcal{P}_{\text{inter}}^{(t)}, q_{\text{inter}})$ for the intra- and inter-group stages, respectively. Specifically, $\Phi$ assigns each candidate $\mathbf{s} \in \mathcal{P}^{(t-1)}$ one of three explicit decisions for the next round:~\textbf{(1) Pruning} ($\mathbf{s} \in \mathcal{P}_{-}^{(t)}$), where candidates exhibiting clear empirical inferiority or unrecoverable defects are permanently removed from the active set to halt further expenditure;~\textbf{(2) Freezing} ($\mathbf{s} \in \mathcal{P}^{(t)}$, \textbf{unscheduled}), where candidates that have already reached a sufficient implementation are kept in $\mathcal{P}^{(t)}$ at their current scores $y(c)$, pausing further steps to avoid unnecessary computation overhead; and~\textbf{(3) Continuation} ($\mathbf{s} \in \mathcal{P}^{(t)}$, \textbf{scheduled}), where one additional step is scheduled exclusively to resolve uncertainties capable of altering the selection of $\Phi$, such as repairing promising defective implementations and resuming under-trained runs. Screening terminates once $q$ valid candidates remain and no candidate requires further continuation, returning $\mathcal{P}^{\star} = \mathcal{P}^{(t)}$.

\begin{table*}[!t]
\renewcommand\arraystretch{1.15}
\centering
\small
\setlength{\tabcolsep}{3pt}
\vspace{-10pt}
\resizebox{\linewidth}{!}{%
\begin{tabular}{ll|*{3}{>{\centering\arraybackslash}m{1.1cm}}|*{7}{>{\centering\arraybackslash}m{1.3cm}}}
\toprule
\rowcolor{TABLE_TITLE} & & \multicolumn{3}{c|}{\textbf{Leaderboard}} & \multicolumn{7}{c}{\textbf{Methods}} \\
\rowcolor{TABLE_TITLE} \multirow{-1.75}{*}{\textbf{Dataset}} & \multirow{-1.75}{*}{\textbf{Metric}} & \textbf{Top 1} & \textbf{Top 2} & \textbf{Top 3} & \makecell{\textbf{Codex}$^{\dagger}$} & \makecell{\textbf{Codex}} & \makecell{\textbf{PI-Auto.}} & \textbf{AiScientist} & \textbf{Arbor} & \textbf{CORAL} & \textbf{GROVE} \\

\noalign{\vskip 3pt}
\rowcolor{TABLE_REGRE}
\multicolumn{12}{c}{\rule[-6pt]{0pt}{16pt}\textbf{Regression Tasks}} \\
\noalign{\vskip 3pt}

Caco2 & MAE $\downarrow$ & 0.256 & 0.274 & 0.276 & 0.283 & \underline{0.279} & 0.290 & \underline{0.279} & 0.325 & 0.306 & \cellcolor{TABLE_REGRE!80}\textbf{0.270} \\

Lipo. & MAE $\downarrow$ & 0.456 & 0.467 & 0.470 & 0.523 & 0.507 & 0.520 & 0.521 & 0.506 & \underline{0.498} & \cellcolor{TABLE_REGRE!80}\textbf{0.430} \\

Sol. & MAE $\downarrow$ & 0.741 & 0.761 & 0.775 & \cellcolor{TABLE_REGRE!80}\textbf{0.729} & 0.738 & \underline{0.735} & 0.746 & 0.742 & 0.736 & \underline{0.735} \\

PPBR & MAE $\downarrow$ & 7.440 & 7.526 & 7.660 & \cellcolor{TABLE_REGRE!80}\textbf{7.164} & 8.006 & 7.397 & 7.415 & 7.584 & 7.390 & \underline{7.386} \\

VDss & Spearman $\uparrow$ & 0.713 & 0.707 & 0.628 & \underline{0.698} & 0.692 & 0.669 & {0.695} & 0.691 & \underline{0.698} & \cellcolor{TABLE_REGRE!80}\textbf{0.709} \\

Half-life & Spearman $\uparrow$ & 0.576 & 0.562 & 0.557 & \underline{0.578} & 0.514 & 0.558 & 0.544 & 0.554 & 0.534 & \cellcolor{TABLE_REGRE!80}\textbf{0.592} \\

CL Hep. & Spearman $\uparrow$ & 0.536 & 0.498 & 0.466 & 0.426 & 0.444 & 0.414 & 0.429 & \underline{0.446} & 0.437 & \cellcolor{TABLE_REGRE!80}\textbf{0.450} \\

CL Micro. & Spearman $\uparrow$ & 0.630 & 0.628 & 0.626 & 0.588 & 0.568 & \underline{0.599} & 0.584 & 0.594 & 0.598 & \cellcolor{TABLE_REGRE!80}\textbf{0.611} \\

LD50 & MAE $\downarrow$ & 0.552 & 0.573 & 0.585 & \cellcolor{TABLE_REGRE!80}\textbf{0.584} & 0.591 & 0.602 & 0.606 & 0.603 & 0.596 & \underline{0.586} \\

\noalign{\vskip 3pt}
\rowcolor{TABLE_CLA}
\multicolumn{12}{c}{\rule[-6pt]{0pt}{16pt}\textbf{Classification Tasks}} \\
\noalign{\vskip 3pt}

HIA & ROC-AUC $\uparrow$ & 0.993 & 0.990 & 0.989 & 0.981 & 0.972 & 0.978 & 0.982 & \underline{0.984} & \underline{0.984} & \cellcolor{TABLE_CLA!80}\textbf{0.992} \\

Pgp & ROC-AUC $\uparrow$ & 0.938 & 0.935 & 0.930 & \cellcolor{TABLE_CLA!80}\textbf{0.937} & 0.922 & 0.928 & 0.924 & 0.930 & 0.927 & \underline{0.931} \\

Bioav. & ROC-AUC $\uparrow$ & 0.753 & 0.749 & 0.748 & 0.685 & 0.669 & \underline{0.714} & 0.699 & 0.684 & 0.712 & \cellcolor{TABLE_CLA!80}\textbf{0.728} \\

BBB & ROC-AUC $\uparrow$ & 0.924 & 0.920 & 0.916 & \underline{0.915} & 0.912 & 0.914 & 0.909 & 0.911 & 0.912 & \cellcolor{TABLE_CLA!80}\textbf{0.919} \\

CYP2C9 Inh. & PR-AUC $\uparrow$ & 0.859 & 0.839 & 0.829 & \cellcolor{TABLE_CLA!80}\textbf{0.802} & 0.784 & \underline{0.798} & 0.796 & 0.793 & 0.791 & 0.789 \\

CYP2D6 Inh. & PR-AUC $\uparrow$ & 0.790 & 0.739 & 0.723 & \underline{0.719} & 0.706 & \underline{0.719} & 0.715 & \underline{0.719} & \cellcolor{TABLE_CLA!80}\textbf{0.721} & 0.712 \\

CYP3A4 Inh. & PR-AUC $\uparrow$ & 0.916 & 0.904 & 0.902 & \underline{0.884} & 0.883 & 0.864 & 0.880 & 0.878 & 0.881 & \cellcolor{TABLE_CLA!80}\textbf{0.888} \\

CYP2C9 Sub. & PR-AUC $\uparrow$ & 0.474 & 0.441 & 0.437 & 0.384 & 0.381 & \underline{0.385} & 0.376 & 0.335 & 0.366 & \cellcolor{TABLE_CLA!80}\textbf{0.391} \\

CYP2D6 Sub. & PR-AUC $\uparrow$ & 0.736 & 0.731 & 0.720 & \underline{0.706} & 0.680 & 0.664 & 0.660 & 0.665 & 0.703 & \cellcolor{TABLE_CLA!80}\textbf{0.708} \\

CYP3A4 Sub. & ROC-AUC $\uparrow$ & 0.667 & 0.663 & 0.662 & 0.643 & 0.653 & 0.645 & \underline{0.655} & \cellcolor{TABLE_CLA!80}\textbf{0.661} & 0.654 & 0.646 \\

hERG & ROC-AUC $\uparrow$ & 0.880 & 0.875 & 0.874 & 0.844 & \underline{0.845} & 0.834 & 0.844 & 0.838 & 0.841 & \cellcolor{TABLE_CLA!80}\textbf{0.850} \\

AMES & ROC-AUC $\uparrow$ & 0.871 & 0.870 & 0.869 & \cellcolor{TABLE_CLA!80}\textbf{0.877} & 0.868 & \underline{0.874} & 0.869 & 0.872 & 0.871 & 0.869 \\

DILI & ROC-AUC $\uparrow$ & 0.956 & 0.925 & 0.919 & \underline{0.925} & 0.922 & 0.892 & 0.919 & 0.912 & 0.907 & \cellcolor{TABLE_CLA!80}\textbf{0.928} \\

\bottomrule
\end{tabular}%
}
\vspace{3pt}
\caption{Main results on 22 TDC-ADMET tasks, alongside official leaderboard Top-3 references. All methods use {DeepSeek-V4-Flash-0731} except Codex$^{\dagger}$, which uses {GPT-5.6 Sol}. \textbf{Bold} with shading and \underline{underlined} denote the best and runner-up results among the compared methods, respectively.}
\label{tab:admet-comparison}
\end{table*}

\noindent\textbf{Dynamic Replenishment.}
Since the initial space $\mathcal{X}_0$ is constructed prior to execution from static diagnostics $\mathcal{C}_{\text{audit}}$, ongoing experimentation may expose task-specific properties and empirical bottlenecks not covered during initial space construction. To adaptively address these emerging characteristics, after each invocation of $\Phi$ at round $t$, GROVE samples newly proposed candidates $\Delta\mathcal{P}_{\text{aux}}^{(t)} \sim p_\theta(\cdot \mid \mathcal{C}_{\text{audit}}, \mathcal{H}_{\text{global}}^{(t)})$ conditioned on the global history $\mathcal{H}_{\text{global}}^{(t)}$ across all active and pruned candidates, provided the current stage has not terminated. Specifically, to preserve direction-specific isolation, the intra-group stage routes $\Delta\mathcal{P}_{\text{aux}}^{(t)}$ into a separate parallel active set $\mathcal{P}_{\text{aux}}^{(t)} \leftarrow \mathcal{P}_{\text{aux}}^{(t)} \cup \Delta\mathcal{P}_{\text{aux}}^{(t)}$ to yield $\mathcal{P}_{\text{aux}}^{\star}$; conversely, the inter-group stage merges $\Delta\mathcal{P}_{\text{aux}}^{(t)}$ directly into the unified active set via $\mathcal{P}_{\text{inter}}^{(t)} \leftarrow \mathcal{P}_{\text{inter}}^{(t)} \cup \Delta\mathcal{P}_{\text{aux}}^{(t)}$. Incorporating continual replenishment generalizes Eq.~\ref{eq: pipeline} to:
\begin{equation}
\begin{aligned}
    \{\mathcal{G}_k\}_{k=1}^{K}
    &\;\xrightarrow[\;q_{\text{intra}}\;]{\;\Phi,\; \{\Delta\mathcal{P}_{\text{aux}}^{(t)}\}\;}\; \Big(\bigcup_{k=1}^{K} \mathcal{P}_k^{\star}\Big) \cup \mathcal{P}_{\text{aux}}^{\star} \\
    &\;\xrightarrow[\;q_{\text{inter}}\;]{\;\Phi,\; \{\Delta\mathcal{P}_{\text{aux}}^{(t)}\}\;}\; \mathcal{P}_{\text{inter}}^{\star}.
\end{aligned}
\end{equation}

\subsection{Collaborative Refinement}
While intra- and inter-group screening yields a set of well-implemented and competitive candidates $\mathcal{P}_{\text{inter}}^{\star} = \{\mathbf{s}_i\}_{i=1}^{q_{\text{inter}}}$, their workspaces have evolved in strict isolation to preserve directional independence. In the final stage, GROVE enables cross-direction synergy to complete optimization. Specifically, following decentralized multi-agent collaboration~\citep{qu2026coral}, each surviving candidate $\mathbf{s}_i$ initializes a dedicated agent from its best validated implementation. The $q_{\text{inter}}$ agents then asynchronously refine and ensemble their solutions by exchanging insights through shared experiment logs, research notes, and read-only peer workspaces, subject to retaining their assigned starting mechanism $\mathbf{s}_i$ as an active predictor to prevent premature collapse onto a single solution. Finally, GROVE selects the solution $c^{\star}$ achieving the best validation score among all valid deliveries $\mathcal{C}_{\text{valid}}$:
\begin{equation}
    c^{\star} = \arg\max_{c \in \mathcal{C}_{\text{valid}}} y(c).
\end{equation}

\section{Experiments}

\subsection{Experimental Settings}

\noindent\textbf{Tasks and Datasets.}
We evaluate GROVE on two scientific benchmarks: TDC-ADMET~\citep{huang2021therapeutics}, comprising 22 molecular property prediction tasks across absorption, distribution, metabolism, excretion, and toxicity; and NatureBench Lite~\citep{wang2026naturebench}, consisting of 10 tasks derived from \emph{Nature}-family publications across six domains. Together, they assess both in-domain specialization and cross-domain generalization. More details are provided in Appendix~\ref{app:datasets}.

\noindent\textbf{Baselines.} We compare GROVE against both the general coding harness Codex~\cite{openai2025codex} and dedicated autonomous research frameworks, including PI-Autoresearch~\cite{cortes2026piautoresearch}, AiScientist~\cite{chen2026toward}, Arbor~\cite{jin2026toward}, and CORAL~\cite{qu2026coral}, using DeepSeek-V4-Flash-0731~\cite{xu2026deepseek} and GPT-5.6 Sol as backbones. More details are in Appendix~\ref{app:baselines}.

\noindent\textbf{Evaluation Protocol.}
Across both benchmarks, we conduct three independent runs per task using the official metrics, allocating one NVIDIA RTX A6000 GPU and a 4-hour research budget per run. 
On TDC-ADMET, agents iterate using validation scores on official data splits while test labels remain strictly held out for final evaluation; on NatureBench Lite, agents receive evaluator feedback relative to the source-paper results, and the top-scoring submission per run undergoes a post-hoc validity assessment. Details are in Appendix~\ref{app:protocol}.

\begin{table}[t]
    \centering
    \renewcommand{\arraystretch}{1.1}
    \setlength{\tabcolsep}{5pt}
    \resizebox{\linewidth}{!}{%
    \begin{tabular}{l|*{5}{>{\centering\arraybackslash}p{1.3cm}}}
        \toprule[1.2pt]
        \rowcolor{TABLE_TITLE}
        \textbf{Methods} &
        \textbf{S} $\uparrow$ &
        \textbf{M} $\uparrow$ &
        $\boldsymbol{\tilde{g}}$ $\uparrow$ &
        $\boldsymbol{\bar{g}}$ $\uparrow$ &
        \textbf{CR} $\uparrow$ \\
        \midrule
        Codex$^{\dagger}$ & 46.7\% & 76.7\% &  0.0671 & -0.0043 & 80.0\% \\
        Codex            & \underline{53.3\%} & \underline{83.3\%} &  0.1195 & \underline{0.1324} & \underline{90.0\%} \\
        PI-auto.         & 40.0\% & 63.3\% &  0.0455 & -0.0451 & 80.0\% \\
        AiScientist      & 46.7\% & 73.3\% &  0.0672 & -0.0023 & 86.7\% \\
        Arbor            & 36.7\% & 50.0\% & -0.0283 & -0.2549 & 63.3\% \\
        CORAL            & \underline{53.3\%} & 76.7\% & \underline{0.1222} & -0.0054 & 80.0\% \\
        GROVE            & \cellcolor{TABLE_NATURE!80}\textbf{70.0\%} & \cellcolor{TABLE_NATURE!80}\textbf{96.7\%} & \cellcolor{TABLE_NATURE!80}\textbf{0.1789} & \cellcolor{TABLE_NATURE!80}\textbf{0.2781} & \cellcolor{TABLE_NATURE!80}\textbf{100.0\%} \\
        \bottomrule
    \end{tabular}%
    }
    \caption{Performance on 10 NatureBench Lite tasks over three runs. Metrics denote Surpass SOTA rate (\textbf{S}), Match SOTA rate (\textbf{M}), median and mean relative performance gains ($\boldsymbol{\tilde{g}}$ and $\boldsymbol{\bar{g}}$), and completion rate (\textbf{CR}). \textbf{Bold} with shading and \underline{underlined} indicate the best and runner-up results, respectively.}
    \label{tab:naturebench-lite}
\end{table}

\subsection{Performance Comparison}
\noindent\textbf{GROVE delivers consistent in-domain gains on TDC-ADMET.}
In Table~\ref{tab:admet-comparison}, GROVE ranks first on 14 and top-two on 18 of the 22 tasks, achieving 1.8\%--3.8\% average relative gains over all six baselines and up to 17.8\% on Lipo. Under the same backbone, GROVE places first on 18 tasks and outperforms structured exploration baselines CORAL and Arbor by 2.6\% and 3.8\% on average. Despite using a lightweight Flash model, GROVE also beats GPT-5.6 Sol-powered Codex$^{\dagger}$ on 15 tasks, matching or exceeding the official TDC Leaderboard Top-3 on 11 tasks and Top-1 on four.

\noindent\textbf{GROVE generalizes effectively across scientific domains on NatureBench Lite.}
In Table~\ref{tab:naturebench-lite}, GROVE ranks strictly first across all five metrics, surpassing the strongest runner-up on each gain metric by 46.4\% in median gain and 110.0\% in mean gain. Notably, all four dedicated research frameworks and Codex$^{\dagger}$ suffer negative mean gains due to invalid or incomplete runs, whereas GROVE achieves 100.0\% completion and $1.46\times$--$3.93\times$ higher positive median gains. Under the same backbone, GROVE delivers $1.50\times$ the median and $2.10\times$ the mean gain of Codex.

\begin{figure}[!t]
    \centering
    \includegraphics[width=\linewidth]{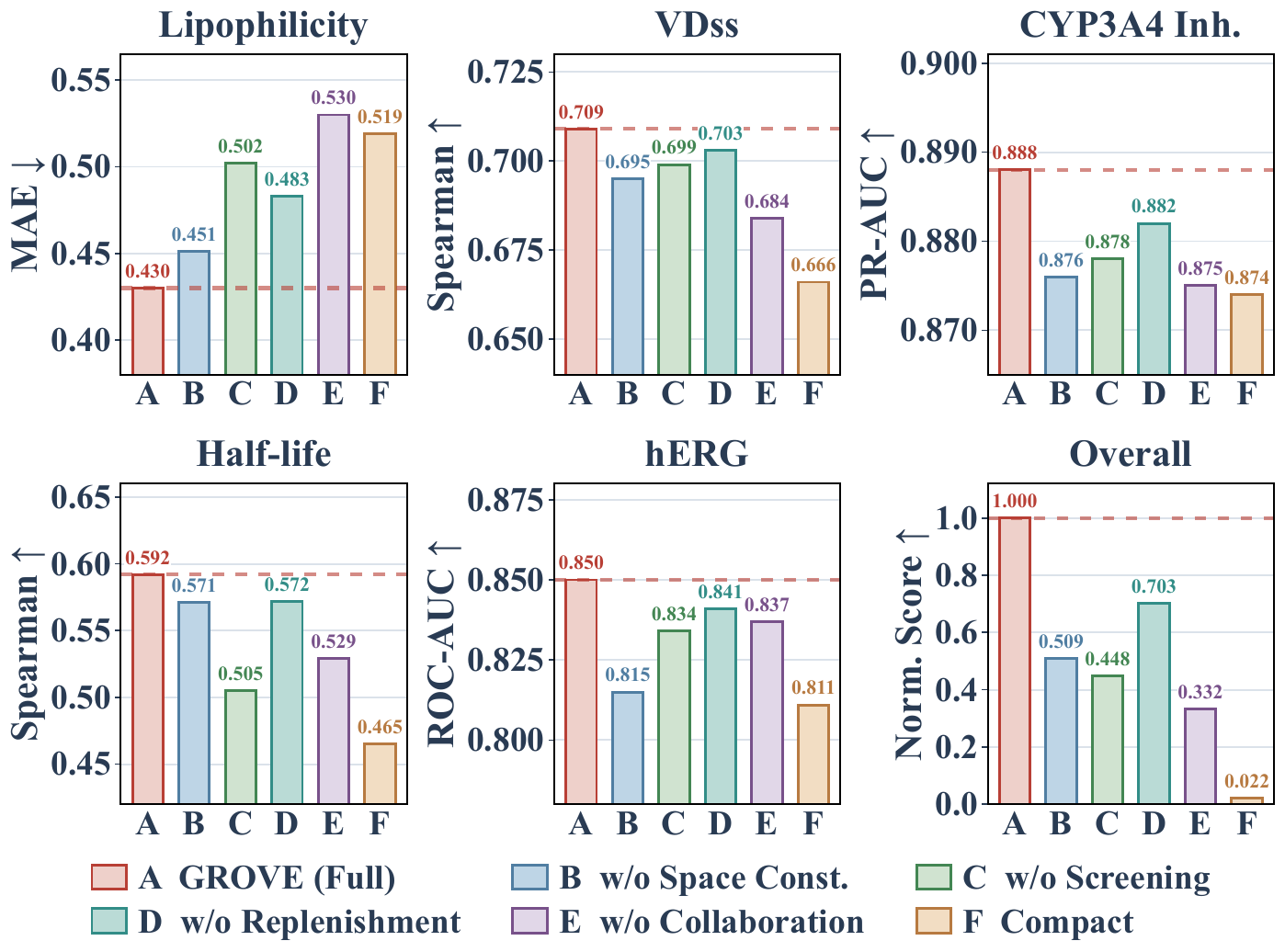}
    \caption{Ablation study of GROVE across five TDC-ADMET tasks and their min--max normalized overall score. Dashed lines indicate the full model's performance. More details are provided in Appendix~\ref{app:ablation}.}
\label{fig:ablation}
\end{figure}

\subsection{Ablation Study}
We compare GROVE (\textbf{A}) against five variants across five tasks spanning all TDC-ADMET categories in Figure~\ref{fig:ablation}:
\textbf{B w/o Space Const} directly proposes $|\mathcal{X}_0|$ candidates without factorized sampling or clustering;
\textbf{C w/o Screening} passes initial runs of all $|\mathcal{X}_0|$ candidates directly to collaboration without $\Phi$;
\textbf{D w/o Replenishment} disables auxiliary proposals $\Delta\mathcal{P}_{\text{aux}}^{(t)}$;
\textbf{E w/o Collaboration} refines $\mathcal{P}^{\star}_\text{inter}$ via a single agent; and
\textbf{F Compact} directly proposes $|\mathcal{P}^{\star}_\text{inter}|$ candidates for $|\mathcal{P}^{\star}_\text{inter}|$-agent refinement without space construction or screening.

\noindent\textbf{Every core mechanism contributes essential and complementary gains.}
In Figure~\ref{fig:ablation}, \textbf{A} leads all five tasks. Removing factorized space construction (\textbf{B}) drops the overall score to 0.509 due to narrow initial priors. Omitting progressive screening (\textbf{C}) or dynamic replenishment (\textbf{D}) lowers scores to 0.448 and 0.703 by diluting budget across noisy candidates or confining search to $\mathcal{X}_0$. Replacing multi-agent refinement (\textbf{E}) causes the largest single-module drop to 0.332 from single-trajectory local optima, while \textbf{F Compact} collapses to 0.022, confirming that collaboration relies on broad exploration and screening for strong starting points.

\begin{figure}[!t]
    \centering
    \includegraphics[width=\linewidth]{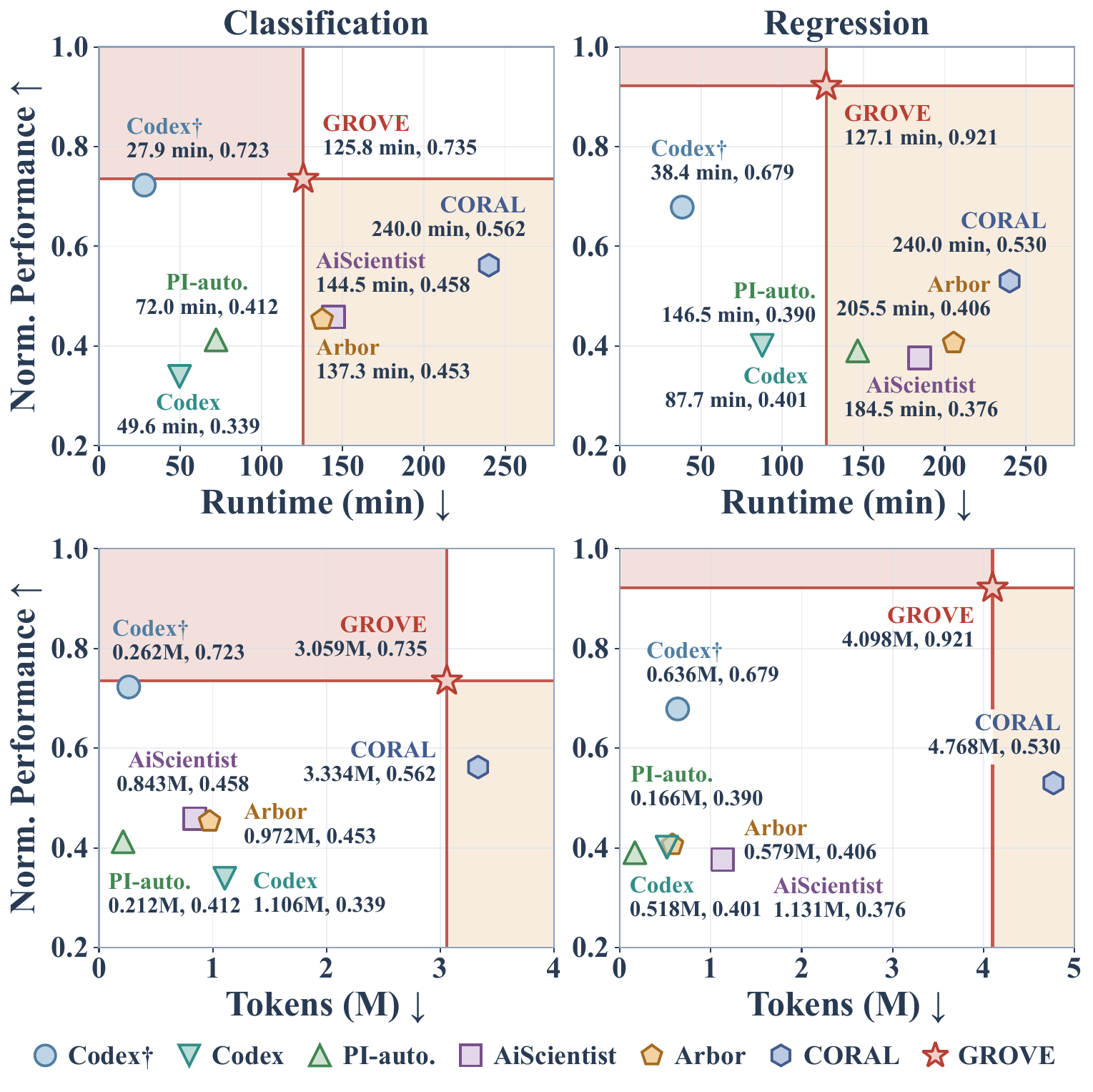}
    \caption{Efficiency versus normalized performance across TDC-ADMET classification and regression tasks. \textbf{Top}: Runtime. \textbf{Bottom}: Uncached token consumption. Upper-left and lower-right shaded regions denote Pareto-superior and GROVE-dominated regimes, respectively.}
\label{fig:tradeoff}
\end{figure}

\subsection{Efficiency-Performance Trade-off}
\noindent\textbf{GROVE achieves the runtime-performance Pareto frontier.}
In Figure~\ref{fig:tradeoff} (top), GROVE attains top normalized scores on classification and regression, cutting runtime by 27.7\% and 39.5\% while boosting scores by 49.7\% and 110.6\% over the average of Arbor, AiScientist, and CORAL. Faster Codex runs plateau at 0.339 and 0.401, while Codex$^{\dagger}$ trails at 0.723 and 0.679.

\noindent\textbf{GROVE trades higher token usage for peak accuracy without losing Pareto optimality.}
In Figure~\ref{fig:tradeoff} (bottom), multi-stage exploration and refinement consume 3.059M and 4.098M uncached tokens per task, yet no baseline enters GROVE's upper-left Pareto region: same-backbone baselines cap at 0.562 and 0.530, and Codex$^{\dagger}$ matches closely on classification while falling short on regression.

\begin{figure}[!t]
    \centering
    \includegraphics[width=\linewidth]{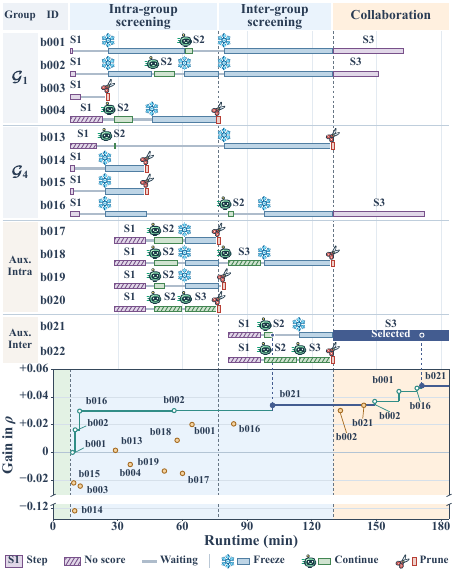}
    \caption{Research trajectory of GROVE on VDss. \textbf{Top:} Lifecycles of initial groups $\mathcal{G}_1, \mathcal{G}_4$ ($\mathcal{G}_2, \mathcal{G}_3$ omitted for clarity) and screening-replenished methods ({Aux.\ Intra}, {Aux.\ Inter}). \textbf{Bottom:} Validation Spearman's $\rho$ gain and running best relative to the initial score.}
\label{fig:vdss_case}
\end{figure}

\subsection{Exploration Analysis}
\noindent\textbf{Staged screening, dynamic replenishment, and collaborative refinement jointly overcome search plateaus.}
On {VDss} in Figure~\ref{fig:vdss_case}, intra- and inter-group screening progressively prune underperforming candidates while freezing strong initial methods. When initial exploration plateaus near $+0.03$ Spearman's $\rho$ gain, an inter-group replenished candidate which is initially unscored at its first step but retained through selective continuation recovers to break the stalemate. Subsequent collaboration across finalists alternately pushes the gain near $+0.05$, crowning the replenished candidate. Further analysis is in Appendix~\ref{sec:screening_replenishment}.

\begin{figure}[!t]
    \centering
    \includegraphics[width=\linewidth]{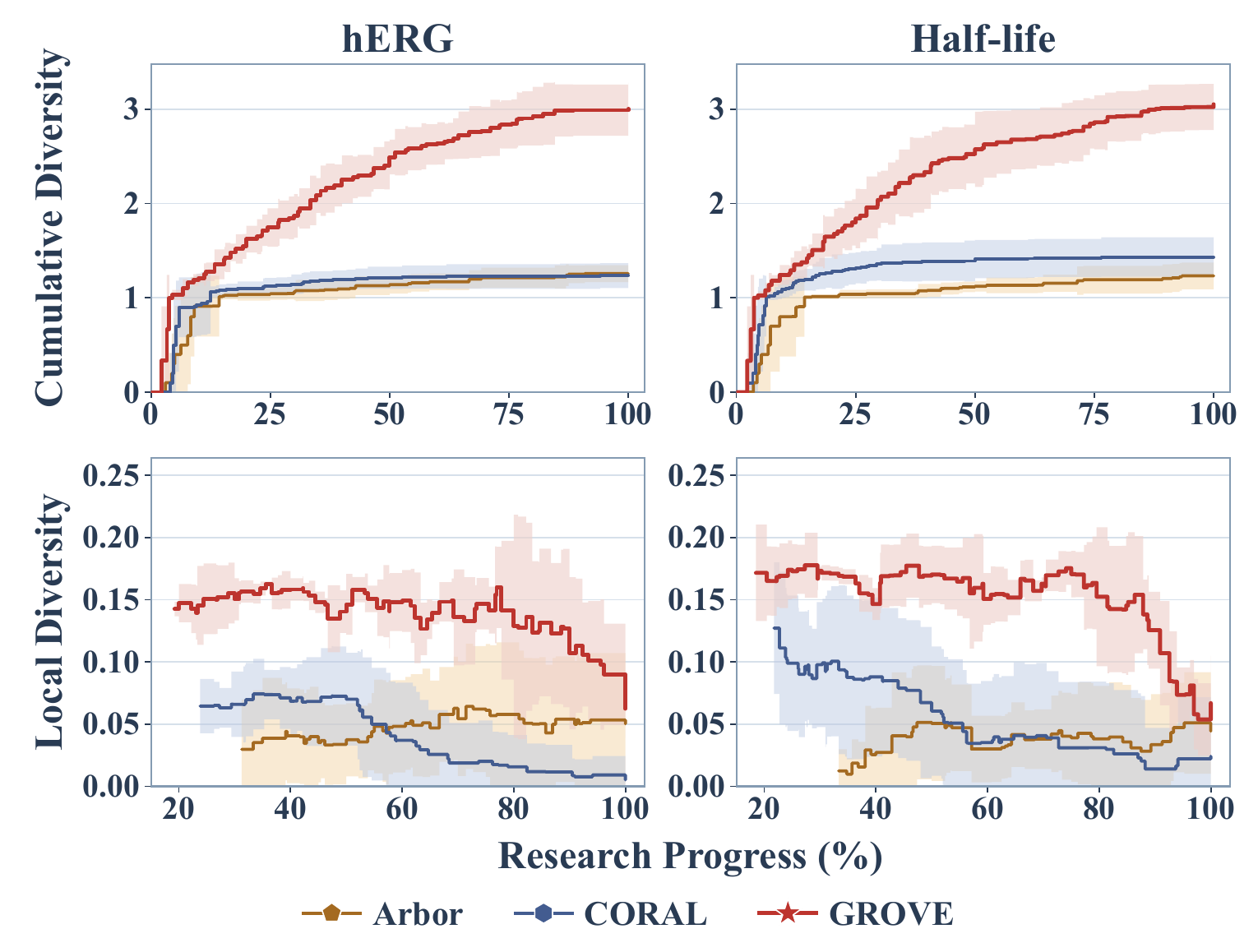}
    \caption{Diversity of explored methods over research. Cumulative diversity adds each method’s distance to its nearest previously evaluated method. Local diversity averages pairwise distances over the last five evaluations. More details are reported in Appendix~\ref{app:diversity_details}}
\label{fig:grove_lines}
\end{figure}

\noindent\textbf{GROVE maintains broad exploration throughout research and converges during refinement.}
In Figure~\ref{fig:grove_lines}, Arbor and CORAL plateau early in cumulative diversity. In contrast, GROVE expands cumulative diversity continuously via broader exploration space and dynamic replenishment, while sustaining consistently higher local diversity across progressive screening. Notably, GROVE's late-stage drop in local diversity occurs only upon entering collaborative refinement, reflecting timely cross-method consolidation among surviving finalists rather than search collapse.

\subsection{Case Study}
\begin{figure}[!t]
    \centering
    \includegraphics[width=\linewidth]{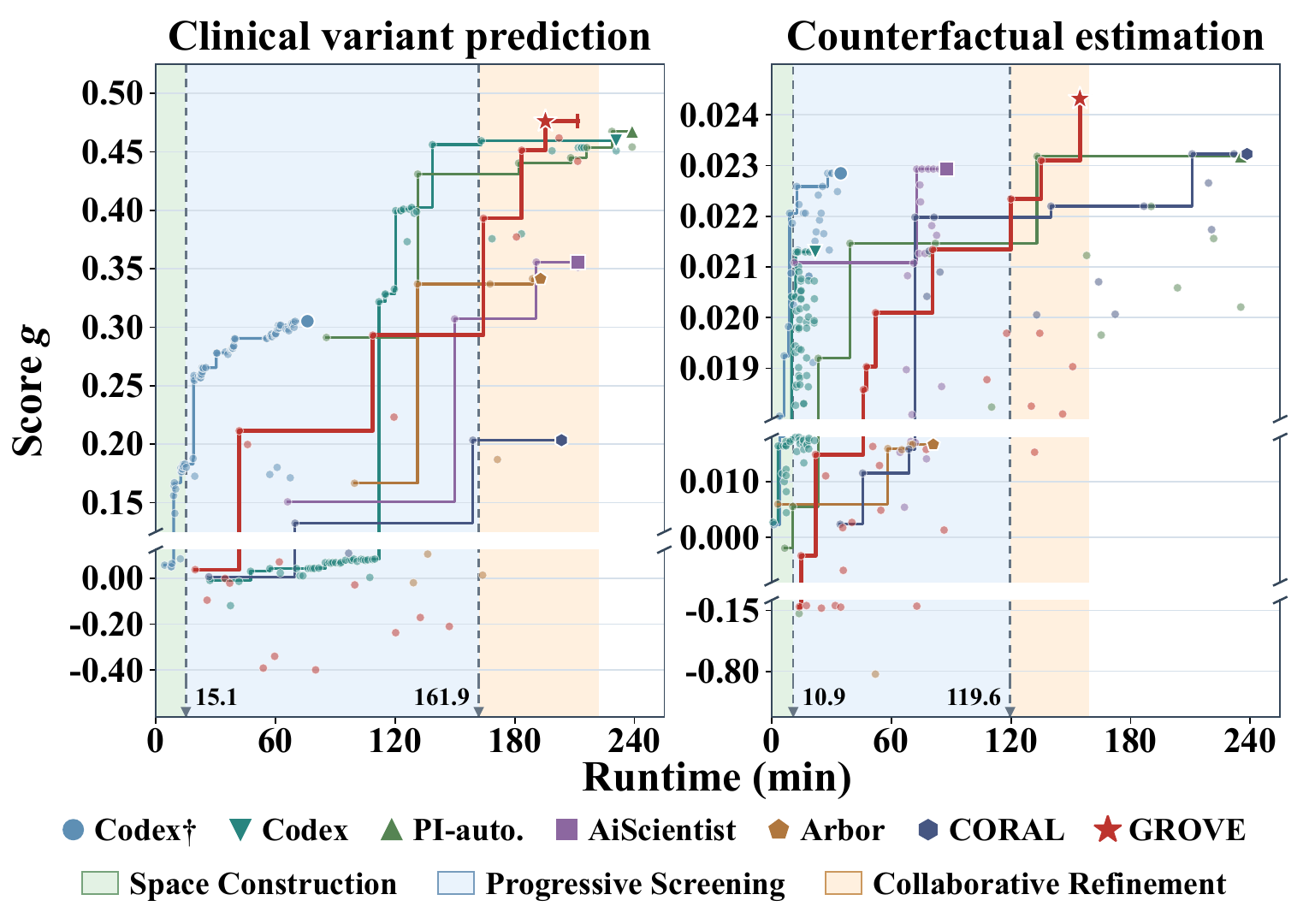}
    \caption{Trajectories on two NatureBench Lite tasks. Hollow markers, step curves, and solid markers denote individual attempts, running-best gains $g$, and final scores; shaded regions mark GROVE's three stages.}
\label{fig:attempts}
\end{figure}

\noindent\textbf{Staged exploration overcomes early stagnation and drives late-stage breakthroughs.}
In Figure~\ref{fig:attempts}, Codex$^{\dagger}$ improves rapidly in early attempts but terminates prematurely at suboptimal scores of 0.3052 and 0.0228, whereas structured baselines such as CORAL, Arbor, and AiScientist settle into extended mid-to-late plateaus due to premature convergence. In contrast, GROVE broadens initial coverage within 15.1 and 10.9 minutes before entering progressive screening, where defective or negative-gain attempts are pruned while selected candidates yield steady step-wise gains. Transitioning to collaborative refinement, GROVE combines insights across its preserved distinct mechanisms to break past baseline plateaus and reach top final scores of 0.4762 and 0.0243 on the two tasks, respectively.

\vspace{-1pt}
\section{Conclusion}
In this paper, we study exploration bottlenecks in autonomous research systems, identifying limited initial coverage and execution-time convergence as two key barriers that trap agents in narrow local refinement. To address these issues, we propose GROVE, a three-stage framework that combines exploration space construction, synchronized progressive screening with dynamic replenishment, and collaborative refinement. Experiments across 22 TDC-ADMET and 10 NatureBench Lite tasks demonstrate that GROVE consistently outperforms existing competitive autonomous research systems.

\section*{Limitations}
\noindent\textbf{Token budget trade-off.}
Although GROVE stays on the token-performance Pareto frontier and uses fewer tokens than comparable multi-agent systems, its multi-stage space construction, progressive screening, and collaborative refinement incur higher token usage than single-trajectory baselines. Under strictly constrained API budgets, users may need to reduce the initial candidate pool or group count, leaving adaptive stage-wise budget allocation as a practical extension.

\noindent\textbf{Extension to compute-heavy tasks.}
GROVE relies on repeated candidate executions and quantitative validation scores to guide progressive screening. While practical for tasks where individual trials complete within minutes or hours, directly applying synchronized multi-candidate screening to compute-heavy workloads that require multi-day training per trial would incur substantial hardware overhead, motivating the integration of low-cost proxy evaluations in future work.

\bibliography{ref}

@article{novikov2025alphaevolve,
  title={Alphaevolve: A coding agent for scientific and algorithmic discovery},
  author={Novikov, Alexander and V{\~u}, Ng{\^a}n and Eisenberger, Marvin and Dupont, Emilien and Huang, Po-Sen and Wagner, Adam Zsolt and Shirobokov, Sergey and Kozlovskii, Borislav and Ruiz, Francisco JR and Mehrabian, Abbas and others},
  journal={arXiv preprint arXiv:2506.13131},
  year={2025}
}

@article{yamada2025ai,
  title={The ai scientist-v2: Workshop-level automated scientific discovery via agentic tree search},
  author={Yamada, Yutaro and Lange, Robert Tjarko and Lu, Cong and Hu, Shengran and Lu, Chris and Foerster, Jakob and Clune, Jeff and Ha, David},
  journal={arXiv preprint arXiv:2504.08066},
  year={2025}
}

@article{huang2021therapeutics,
  title={Therapeutics data commons: Machine learning datasets and tasks for drug discovery and development},
  author={Huang, Kexin and Fu, Tianfan and Gao, Wenhao and Zhao, Yue and Roohani, Yusuf and Leskovec, Jure and Coley, Connor W and Xiao, Cao and Sun, Jimeng and Zitnik, Marinka},
  journal={arXiv preprint arXiv:2102.09548},
  year={2021}
}

@article{zhou2026admet,
  title={ADMET-EvO: a self-evolving scientific agent for sustained research across heterogeneous tasks},
  author={Zhou, Yiling and Wang, Yilin and Wang, Jianmin and Zhu, Heqin and Wang, Zirui and Hiesh, Chang-yu and Ying, Kejun and Wang, Jiaqi and Xu, Yuzhi and Hou, Tingjun and others},
  journal={arXiv preprint arXiv:2609.10121},
  year={2026}
}

@misc{karpathy2026autoresearch,
  author       = {Karpathy, Andrej},
  title        = {autoresearch: AI agents running research on single-GPU nanochat training automatically},
  year         = {2026},
  howpublished = {\url{https://github.com/karpathy/autoresearch}},
  note         = {GitHub repository}
}

@article{wang2026naturebench,
  title={NatureBench: Can Coding Agents Match the Published SOTA of Nature-Family Papers?},
  author={Wang, Yuru and Cheng, Lejun and Zuo, Yuxin and Zeng, Sihang and He, Bingxiang and Jiang, Che and Yang, Junlin and Wang, Yuchong and Zhao, Kaikai and Huang, Weifeng and others},
  journal={arXiv preprint arXiv:2606.24530},
  year={2026}
}

@article{ouyang2025kernelbench,
  title={Kernelbench: Can llms write efficient gpu kernels?},
  author={Ouyang, Anne and Guo, Simon and Arora, Simran and Zhang, Alex L and Hu, William and R{\'e}, Christopher and Mirhoseini, Azalia},
  journal={arXiv preprint arXiv:2502.10517},
  year={2025}
}

@article{jin2026toward,
  title={Toward generalist autonomous research via hypothesis-tree refinement},
  author={Jin, Jiajie and Hu, Yuyang and Qiu, Kai and Dai, Qi and Luo, Chong and Dong, Guanting and Li, Xiaoxi and Zhao, Tong and Ma, Xiaolong and Zhang, Gongrui and others},
  journal={arXiv preprint arXiv:2606.11926},
  year={2026}
}

@article{qu2026coral,
  title={Coral: Towards autonomous multi-agent evolution for open-ended discovery},
  author={Qu, Ao and Zheng, Han and Zhou, Zijian and Yan, Yihao and Tang, Yihong and Ong, Shao Yong and Hong, Fenglu and Zhou, Kaichen and Jiang, Chonghe and Kong, Minwei and others},
  journal={arXiv preprint arXiv:2604.01658},
  year={2026}
}

@article{pu2025piflow,
  title={Piflow: Principle-aware scientific discovery with multi-agent collaboration},
  author={Pu, Yingming and Lin, Tao and Chen, Hongyu},
  journal={arXiv preprint arXiv:2505.15047},
  year={2025}
}

@article{tang2026ai,
  title={Ai-researcher: Autonomous scientific innovation},
  author={Tang, Jiabin and Xia, Lianghao and Li, Zhonghang and Huang, Chao},
  journal={Advances in Neural Information Processing Systems},
  volume={38},
  pages={9481--9520},
  year={2026}
}

@article{antoniades2026heuresis,
  title={Heuresis: Search Strategies for Autonomous AI Research Agents Across Quality, Diversity and Novelty},
  author={Antoniades, Antonis and Nathani, Deepak and Saha, Ritam and Amayuelas, Alfonso and Bercovich, Ivan and Weng, Zhaotian and Baskaran, Vignesh and Bhatia, Kunal and Wang, William Yang},
  journal={arXiv preprint arXiv:2606.25198},
  year={2026}
}

@article{sakarvadia2026initialization,
  title={Initialization Improves LLM-Driven Discovery},
  author={Sakarvadia, Mansi and Ciccone, Marco and Raffel, Colin},
  journal={arXiv preprint arXiv:2610.00707},
  year={2026}
}

@article{cai2026fork,
  title={Fork-and-flush: Escaping idea basins in autoresearch agents},
  author={Cai, Ziyang and Ziakas, Christos and Kontonis, Vasilis and Pearce, Tim and Sen, Siddhartha and Krishnamurthy, Akshay and Garg, Shivam and Papailiopoulos, Dimitris},
  journal={arXiv preprint arXiv:2610.07447},
  year={2026}
}

@article{zhong2026automating,
  title={Automating ML for Science: Can Frontier Agents Climb Scientific Hills in the Wild?},
  author={Zhong, Ming and Li, Stacy and Carlini, Nicholas and Jagielski, Matthew},
  journal={arXiv preprint arXiv:2610.28763},
  year={2026}
}

@article{lyu2026evoscientist,
  title={Evoscientist: Towards multi-agent evolving ai scientists for end-to-end scientific discovery},
  author={Lyu, Yougang and Zhang, Xi and Zhao, Yuyue and Papakostas, Konstantinos and Yi, Xinhao and Guo, Shuyu and Hu, Wenxiang and Piotrowski, Jan and Kaliski, Jakub and Urbani, Jacopo and others},
  journal={arXiv preprint arXiv:2603.08127},
  year={2026}
}

@article{xu2026nanoresearch,
  title={NanoResearch: Co-Evolving Skills, Memory, and Policy for Personalized Research Automation},
  author={Xu, Jinhang and Zhu, Qiyuan and Wu, Yujun and Wang, Zirui and Zhang, Dongxu and Tian, Marcia and Duan, Yiling and Li, Siyuan and Wei, Jingxuan and Han, Sirui and others},
  journal={arXiv preprint arXiv:2605.10813},
  year={2026}
}

@article{li2026argus,
  title={Argus: A General-Purpose Agentic Reasoning Runtime for Long-Horizon Tasks},
  author={Li, Boxiu and Wen, Zimo and Fan, Yijia and Wen, Chuan and Yang, Fan and Guo, Hangxi and Wu, Jiaao and Zhang, Jiachen and Lei, Junxiang and Li, Mukai and others},
  journal={arXiv preprint arXiv:2608.05144},
  year={2026}
}

@article{yang2026aris,
  title={Aris: Autonomous research via adversarial multi-agent collaboration},
  author={Yang, Ruofeng and Li, Yongcan and Li, Shuai},
  journal={arXiv preprint arXiv:2605.03042},
  year={2026}
}

@article{romera2024mathematical,
  title={Mathematical discoveries from program search with large language models},
  author={Romera-Paredes, Bernardino and Barekatain, Mohammadamin and Novikov, Alexander and Balog, Matej and Kumar, M Pawan and Dupont, Emilien and Ruiz, Francisco JR and Ellenberg, Jordan S and Wang, Pengming and Fawzi, Omar and others},
  journal={Nature},
  volume={625},
  number={7995},
  pages={468--475},
  year={2024},
  publisher={Nature Publishing Group UK, London}
}

@inproceedings{chen2026toward,
  title={Toward autonomous long-horizon engineering for ml research},
  author={Chen, Guoxin and Chen, Jie and Chen, Lei and Jiale, Zhao and Meng, Fanzhe and Zhao, Wayne Xin and Song, Ruihua and Chen, Cheng and Wen, Ji-Rong and Jia, Kai},
  booktitle={Findings of the Association for Computational Linguistics: EMNLP 2026},
  pages={47116--47131},
  year={2026}
}

@article{yang2026frontis,
  title={Frontis-MA1: Training an AI4AI model towards recursive self-improvement in machine learning engineering},
  author={Yang, Junlin and Jiang, Che and Fu, Yu and Luo, Tianwei and Ren, Can and Wang, Weizhi and Zhao, Kaikai and Liu, Hongyi and Zuo, Yuxin and Wang, Yuru and others},
  journal={arXiv preprint arXiv:2607.28568},
  year={2026}
}

@article{zhang2026aibuildai,
  title={AIBuildAI-2: A Knowledge-Enhanced Agent for Automatically Building AI Models},
  author={Zhang, Ruiyi and Qin, Peijia and Cao, Qi and Zhang, Li and Xie, Pengtao},
  journal={arXiv preprint arXiv:2605.27873},
  year={2026}
}

@article{liu2026janus,
  title={JANUS: Enhancing Long-Horizon Autonomous Research with Co-Evolving World Models},
  author={Liu, Mengdi and Jia, Chenghao and Chang, Hong and He, Mingjie and Shan, Shiguang and Chen, Xilin},
  journal={arXiv preprint arXiv:2610.13194},
  year={2026}
}

@article{agarwal2026duodiscover,
  title={DuoDiscover: Scaling Autonomous Discovery Beyond the Evaluation Bottleneck},
  author={Agarwal, Shubham and Gupta, Akshat and Heddes, Mike and Soylu, Dilara and Meng, Rui and Kon, Patrick Tser Jern and Chen, Jiefeng and Cemri, Mert and Liu, Shu and Gonzalez, Abe and others},
  journal={arXiv preprint arXiv:2610.17184},
  year={2026}
}

@article{juneja2026learning,
  title={Learning the ARTS of Search for Automated Discovery},
  author={Juneja, Gurusha and Jain, Arnav Kumar and Nathani, Deepak and Wang, William Yang and Wang, Xin Eric},
  journal={arXiv preprint arXiv:2606.21891},
  year={2026}
}

@article{yu2026large,
  title={Large Discovery Models: Empirically-grounded Model-Based Open-Ended Search},
  author={Yu, Zhongwei and Song, Yan and Yan, Xue and Liu, Anjie and Lu, Xingyu and Chen, Yihang and Zhou, Huichi and Guo, Siyuan and Sun, Luoyang and Chen, Sihan and others},
  journal={arXiv preprint arXiv:2608.15669},
  year={2026}
}

@article{ren2026coral,
  title={Coral Discovery: The Division of Cognitive Labor in Autonomous Research},
  author={Ren, Xinxing and Zang, Qianbo and Wang, Ziyan and Deb, Suman and Yang, Qiang and Forder, Caelum and Carroll, Peter and Gevero, Gilead and Liu, Jing and Du, Yali and others},
  journal={arXiv preprint arXiv:2610.33281},
  year={2026}
}

@article{xu2026deepseek,
  title={Deepseek-v4: Towards highly efficient million-token context intelligence},
  author={Xu, Anyi and Lin, Bangcai and Xue, Bing and Wang, Bingxuan and Xu, Bingzheng and Wu, Bochao and Zhang, Bowei and Lin, Chaofan and Dong, Chen and Ling, Chenchen and others},
  journal={arXiv preprint arXiv:2606.19348},
  year={2026}
}

@misc{openai2025codex,
  title={OpenAI Codex CLI: Lightweight Coding Agent for the Terminal},
  author={{OpenAI}},
  year={2025},
  howpublished={\url{https://github.com/openai/codex}},
  note={Accessed: 2026}
}

@misc{cortes2026piautoresearch,
  title={{pi-autoresearch}: Autonomous Experiment Loop Extension for Pi},
  author={Cort{\'e}s, David},
  year={2026},
  howpublished={\url{https://github.com/davebcn87/pi-autoresearch}}
}

@article{wong2026simplestrat,
  title={Simplestrat: Diversifying language model generation with stratification},
  author={Wong, Justin and Orlovskiy, Yury and Shypula, Alexander and Luo, Michael and Seshia, Sanjit and Gonzalez, Joseph},
  journal={Advances in Neural Information Processing Systems},
  volume={38},
  pages={116906--116935},
  year={2026}
}

@article{fu2026evidence,
  title={Evidence-Driven Discovery Loops for AI-Train-AI: From Trials to Better Decisions},
  author={Fu, Yu and Wang, Weizhi and Jiang, Che and Wang, Yuru and Yang, Junlin and Zhou, Bowen and Zhang, Kaiyan},
  journal={arXiv preprint arXiv:2612.26017},
  year={2026}
}

\clearpage
\newpage

\appendix
\section*{Appendix}
\label{sec:appendix}

\section{Details of Pilot Exploration Analysis}
\label{app:pilot}

This section details the experimental protocols, method identification rules, and statistical definitions underlying the pilot exploration analyses of Arbor and CORAL in Figure~\ref{fig:intro_phenomenon} and Figure~\ref{fig:method_weight}.

\subsection{Setup}
\label{app:pilot-setup}

\noindent\textbf{Tasks and Execution Environment.}
Across all pilot experiments, both Arbor~\cite{jin2026toward} and CORAL~\cite{qu2026coral} use DeepSeek-V4-Flash-0731~\cite{xu2026deepseek} as the backbone model and run for 10 independent trials per task, each allocated a 4-hour research budget on one NVIDIA RTX A6000 GPU. Both frameworks retain their native orchestration mechanisms.

\subsection{Method Effort Proportion in Arbor}
\label{app:pilot-arbor}

\noindent\textbf{Trajectory Extraction.}
For run $r$ on dataset $d$, we extract all valid evaluated submissions $\mathcal{D}_{d,r} = (m_{r,1}, \dots, m_{r,T_r})$ across development and merge phases. Repeated evaluations of the same method are retained individually. To align diverse method sets across runs, we assign each method $m$ in run $r$ a fixed rank $\pi_r(m) \in \{1, \dots, K_r\}$ by descending run-total evaluation count (breaking ties by earlier first appearance). Across all runs, $\max_r K_r = 6$, so six color bands cover all explored.

\noindent\textbf{Recency-Weighted Share and Aggregation.}
At normalized progress $p_{r,t} = (t-1)/(T_r - 1) \in [0, 1]$ ($t \in \{1, \dots, T_r\}$), we compute exponentially decayed evaluation shares with half-life $h = 0.25$:
\begin{equation}
P_{r,k}(t) = \frac{\sum_{j=1}^{t} \mathbb{I}\big[\pi_r(m_{r,j}) = k\big]\, 2^{-(p_{r,t} - p_{r,j})/h}}{\sum_{j=1}^{t} 2^{-(p_{r,t} - p_{r,j})/h}}.
\end{equation}
Each trajectory is treated as a right-continuous step function over $p \in [0, 1]$, averaged equally across runs, and smoothed on a 1,001-point uniform grid via a 1D Gaussian kernel ($\sigma = 0.02$) before renormalizing to unity.

\subsection{Pairwise Method Similarity in CORAL}
\label{app:pilot-coral}

\noindent\textbf{Semantic Method Encoding.}
To capture structural relatedness beyond exact label matching, we assign each method's canonical representation and backbone families objective technical descriptions (excluding performance scores and task or run metadata) and encode them via frozen \texttt{all-MiniLM-L6-v2} into L2-normalized vectors $\mathbf{z}_{r,i}, \mathbf{z}_{b,i} \in \mathbb{R}^{384}$ for method $m_i$. Pairwise method similarity averages the two component cosines without dataset-specific rescaling:
\begin{equation}
s(m_i, m_j) = \frac{1}{2}\big(\mathbf{z}_{r,i}^\top \mathbf{z}_{r,j} + \mathbf{z}_{b,i}^\top \mathbf{z}_{b,j}\big).
\end{equation}

\noindent\textbf{Asynchronous State Alignment.}
We index four agents in CORAL by the global submission step $t \in \{1, \dots, T_r\}$ at normalized progress $p_{r,t} = (t-1)/(T_r - 1)$. A valid submission updates only the submitting agent's active method $m_{r,a}(t)$ while others retain their latest valid state (failed submissions advance $t$ without state updates). Team similarity averages over all $\binom{4}{2} = 6$ pairs:
\begin{equation}
S_r(t) = \frac{1}{6} \sum_{1 \le a < b \le 4} s_{r,ab}(t),
\end{equation}
setting $s_{r,ab}(t) = s(m_{r,a}(t), m_{r,b}(t))$ once both agents have a valid evaluation and $0$ otherwise (so early rises from $S_r(1) = 0$ reflect both initial agent completions and directional convergence). We interpolate $\{(p_{r,t}, S_r(t))\}_{t=1}^{T_r}$ per run via shape-preserving PCHIP onto a shared 1,001-point grid combined with observed nodes to plot individual runs, pointwise median $M(p)$, interquartile range, and linearly interpolated crossings $p_\gamma = \inf\{p : M(p) \ge \gamma\}$ for $\gamma \in \{0.50, 0.95\}$.

\subsection{Proposal Frequency versus Performance}
\label{app:pilot-distribution}

\noindent\textbf{Bidirectional Conditional Rollouts.}
We construct an independent reference method pool $\mathcal{X}_{\mathrm{ref}}$ on \textit{hERG} and \textit{Half-life} via repeated sampling without replacement along the backbone and representation two dimensions. Across both conditions, DeepSeek-V4-Flash-0731 executes 10 rollout chains of length 10. At step $j \in \{1, \dots, 10\}$, the agent is prompted in a fresh context with the task specification and an exclusion list of raw methods from steps $\{1, \dots, j-1\}$, without code execution. Canonicalizing and deduplicating all proposals yields 178 distinct representation--backbone pairs on \textit{hERG} and 153 on \textit{Half-life}.

\noindent\textbf{Rank-Weighted Proposal Frequency.}
For each canonical representation (or backbone), we record its first-appearance step in $\{1, \dots, 10\}$ per chain (assigning $11$ if absent) and average over all representation chains (or backbone chains) to obtain mean rank $\bar{\rho}_{\mathrm{rep}}(m)$ (or $\bar{\rho}_{\mathrm{mod}}(m)$). Mapping mean ranks linearly via $w_{\mathrm{rep}}(m) = (11 - \bar{\rho}_{\mathrm{rep}}(m))/10$ and $w_{\mathrm{mod}}(m) = (11 - \bar{\rho}_{\mathrm{mod}}(m))/10$, we normalize their product across the valid evaluated reference set $\mathcal{X}_d^{\mathrm{valid}}$ to obtain the percentage proposal frequency on the vertical axis of Figure~\ref{fig:method_weight}:
\begin{equation}
F_d(m) = \frac{w_{\mathrm{rep}}(m)\, w_{\mathrm{mod}}(m)}{\sum_{m' \in \mathcal{X}_d^{\mathrm{valid}}} w_{\mathrm{rep}}(m')\, w_{\mathrm{mod}}(m')}.
\end{equation}

\noindent\textbf{Independent Reference Evaluation.}
To isolate intrinsic method quality from search budget disparities, each candidate $m \in \mathcal{X}_{\mathrm{ref}}$ is implemented and tuned in isolated 1-hour DeepSeek-V4-Flash-0731 sessions under the single-pipeline constraint (no cross-session sharing, family substitution, or multi-model blending). Then each candidate is evaluated across five official TDC test splits.

\section{Implementation Details}

\subsection{Details of Datasets}
\label{app:datasets}

\begin{table*}[t]
\centering
\small
\renewcommand{\arraystretch}{1.15}
\setlength{\tabcolsep}{5pt}
\resizebox{\textwidth}{!}{%
\begin{tabular}{ll l r l l}
\toprule
\rowcolor{TABLE_TITLE}
\textbf{Category} & \textbf{Dataset} &
\textbf{Prediction Target} & \textbf{Size} &
\textbf{Task Type} & \textbf{Metric} \\
\midrule

\multirow{6}{*}{Absorption}
& Caco2 & Intestinal permeability in Caco-2 cells
& 910 & Regression & MAE $\downarrow$ \\
& HIA & Human intestinal absorption
& 578 & Classification & ROC-AUC $\uparrow$ \\
& Pgp & P-glycoprotein inhibition
& 1,218 & Classification & ROC-AUC $\uparrow$ \\
& Bioavailability & Oral bioavailability
& 640 & Classification & ROC-AUC $\uparrow$ \\
& Lipophilicity & Molecular lipophilicity
& 4,200 & Regression & MAE $\downarrow$ \\
& Solubility & Aqueous solubility
& 9,982 & Regression & MAE $\downarrow$ \\

\midrule

\multirow{3}{*}{Distribution}
& BBB & Blood--brain barrier penetration
& 2,030 & Classification & ROC-AUC $\uparrow$ \\
& PPBR & Human plasma protein binding rate
& 2,790 & Regression & MAE $\downarrow$ \\
& VDss & Volume of distribution at steady state
& 1,130 & Regression & Spearman $\uparrow$ \\

\midrule

\multirow{6}{*}{Metabolism}
& CYP2C9 Inh. & CYP2C9 inhibition
& 12,092 & Classification & PR-AUC $\uparrow$ \\
& CYP2D6 Inh. & CYP2D6 inhibition
& 13,130 & Classification & PR-AUC $\uparrow$ \\
& CYP3A4 Inh. & CYP3A4 inhibition
& 12,328 & Classification & PR-AUC $\uparrow$ \\
& CYP2C9 Sub. & CYP2C9 substrate identification
& 669 & Classification & PR-AUC $\uparrow$ \\
& CYP2D6 Sub. & CYP2D6 substrate identification
& 667 & Classification & PR-AUC $\uparrow$ \\
& CYP3A4 Sub. & CYP3A4 substrate identification
& 670 & Classification & ROC-AUC $\uparrow$ \\

\midrule

\multirow{3}{*}{Excretion}
& Half-life & Drug elimination half-life
& 667 & Regression & Spearman $\uparrow$ \\
& CL Hep. & Hepatocyte intrinsic clearance
& 1,213 & Regression & Spearman $\uparrow$ \\
& CL Micro. & Microsomal intrinsic clearance
& 1,102 & Regression & Spearman $\uparrow$ \\

\midrule

\multirow{4}{*}{Toxicity}
& LD50 & Acute oral toxicity in rats
& 7,385 & Regression & MAE $\downarrow$ \\
& hERG & hERG potassium channel blockade
& 655 & Classification & ROC-AUC $\uparrow$ \\
& AMES & Mutagenicity in the Ames assay
& 7,278 & Classification & ROC-AUC $\uparrow$ \\
& DILI & Drug-induced liver injury
& 475 & Classification & ROC-AUC $\uparrow$ \\

\bottomrule
\end{tabular}%
}
\caption{Overview of the 22 datasets in TDC-ADMET.
Size denotes the total number of samples across the training,
validation, and test sets. Arrows indicate whether higher
or lower values are preferred.}
\label{tab:admet-datasets}
\end{table*}
\begin{table*}[t]
\centering
\small
\renewcommand{\arraystretch}{1.25}
\setlength{\tabcolsep}{5pt}
\begin{tabularx}{\textwidth}{
    >{\raggedright\arraybackslash}p{2.5cm}
    >{\raggedright\arraybackslash}p{4.0cm}
    >{\raggedright\arraybackslash}X}
\toprule
\rowcolor{TABLE_TITLE}
\textbf{Domain} & \textbf{Task} & \textbf{Description} \\
\midrule

\multirow{3}{2.5cm}{Cellular Omics}
& Spatial RNA Velocity Inference
& Infer cellular developmental time and RNA velocity from
spliced and unspliced RNA counts together with spatial
coordinates. \\

& Disease-Specific Variant Effect Prediction
& Predict the pathogenicity of genetic variants from paired
wild-type and variant sequences, covering cardiovascular
diseases and RNA splicing regulation. \\

& Metabolomic Profile Prediction
& Predict the concentrations of multiple metabolites from
the relative abundances of microbial taxa. \\

\midrule

\multirow{2}{2.5cm}{Protein Biology}
& Protein Variant Effect Prediction
& Predict the functional effects of amino acid substitutions
using protein variant sequences, structural information,
and experimentally measured functional scores. \\

& Lasso Peptide Property Prediction
& Determine cyclase--peptide compatibility and predict
the RNA polymerase inhibitory activity of lasso peptide
variants from amino acid sequences. \\

\midrule

\multirow{2}{2.5cm}{Physical Modeling}
& Anomalous Diffusion Detection
& Identify out-of-distribution dynamics, classify diffusion
mechanisms, and estimate anomalous diffusion exponents
from two-dimensional particle trajectories. \\

& Zeolite--Molecule Binding Affinity Prediction
& Predict binding compatibility, binding energies, and
molecular loading from the physical descriptors of
molecules and zeolite frameworks. \\

\midrule

Biomedical Modeling
& Spatial Clustering of Single-Molecule Localizations
& Identify spatial clusters and distinguish background noise
in two-dimensional point clouds obtained from
single-molecule localization microscopy. \\

\midrule

Molecular Design
& Molecular Property Prediction
& Predict molecular properties from chemical structures
across 13 classification and regression datasets, with
additional unlabeled molecules available for pretraining. \\

\midrule

Relational Reasoning
& Categorical Counterfactual Outcome Estimation
& Estimate factual and counterfactual categorical outcomes
for individuals under observed and alternative treatment
assignments, given their covariates and latent variables. \\

\bottomrule
\end{tabularx}
\caption{Overview of the ten tasks in NatureBench Lite,
covering six scientific domains. Each task is derived from
a published scientific study and may comprise multiple
instances with distinct datasets or prediction targets.}
\label{tab:naturebench-datasets}
\end{table*}

\noindent\textbf{TDC-ADMET.}
The ADMET benchmark from Therapeutics Data Commons
(TDC)~\citep{huang2021therapeutics} comprises 22 molecular
property prediction tasks covering five fundamental aspects
of drug discovery, namely absorption, distribution, metabolism,
excretion, and toxicity. Given molecular structures represented
as SMILES strings, agents are tasked with developing predictive
models for the corresponding physicochemical, pharmacokinetic,
or toxicological properties.

The benchmark consists of 13 binary classification tasks and
9 regression tasks, with substantial variation in dataset size,
label distribution, and prediction targets. All datasets adopt
scaffold-based splits to evaluate generalization to structurally
distinct molecules. Classification tasks are evaluated using
the area under the receiver operating characteristic curve
(ROC-AUC) or the precision--recall curve (PR-AUC), while
regression tasks use mean absolute error (MAE) or Spearman's
rank correlation coefficient. Table~\ref{tab:admet-datasets}
summarizes the individual datasets and their evaluation metrics.

\noindent\textbf{NatureBench Lite.}
NatureBench~\citep{wang2026naturebench} is a multidisciplinary
benchmark derived from peer-reviewed publications in the
Nature family of journals. We adopt NatureBench Lite, a
lightweight subset comprising 10 tasks across six scientific
domains, including cellular omics, protein biology, physical
modeling, biomedical modeling, molecular design, and relational
reasoning.

Each task provides a scientific problem description, the
associated data, and a task-specific evaluation environment,
while withholding the original methodological solution.
Agents are required to independently formulate, implement,
and evaluate approaches to the underlying scientific problem.
The tasks encompass diverse problem formulations, ranging
from supervised prediction and unsupervised inference to
spatial clustering, out-of-distribution detection, and
counterfactual estimation. Several tasks further comprise
multiple instances with distinct datasets or prediction
targets. Table~\ref{tab:naturebench-datasets} shows
the objectives of all ten tasks.

\subsection{Details of Baselines}
\label{app:baselines}

We compare GROVE against six baseline configurations spanning five autonomous research frameworks, including general-purpose coding agents, iterative experimentation systems, tree-based
search, and multi-agent collaboration.
We use the official implementations of these frameworks and
retain their original mechanisms. We adapt their task
interfaces, execution environments, evaluation procedures, and
submission protocols to the corresponding benchmarks for a fair comparison.

\begin{itemize}[leftmargin=*]
    \item \textbf{Codex \& Codex$^{\dagger}$}.
    We employ the native Codex CLI with DeepSeek-V4-Flash and
    GPT-5.6 as the underlying models, respectively.
    Both configurations follow the same agent workflow and
    benchmark interaction protocol.

    \item \textbf{PI-autoresearch}~\citep{cortes2026piautoresearch}.
    PI-autoresearch automates iterative experimentation through
    a metric-driven optimization loop. The agent repeatedly
    modifies its implementation, executes experiments, and
    retains or discards changes according to the observed
    performance. We preserve its native experiment management
    and automatic continuation mechanisms, adapting the
    experimental scripts and optimization metrics to each task.
    We use the implementation available at
    \url{https://github.com/davebcn87/pi-autoresearch}.

    \item \textbf{AiScientist}~\citep{chen2026toward}.
    AiScientist employs a hierarchical multi-agent architecture
    in which a main agent coordinates specialized subagents for
    data analysis, research planning, implementation, and
    experimentation. These agents exchange intermediate results
    through a shared file-based workspace.
    We retain its original orchestration engine and communication
    mechanisms while adapting the task instructions and submission
    validation procedures to our benchmarks.
    We use the implementation available at
    \url{https://github.com/AweAI-Team/AiScientist}.

    \item \textbf{Arbor}~\citep{jin2026toward}.
    Arbor organizes autonomous research as a hypothesis tree,
    where a coordinator proposes research directions and
    delegates their implementation and evaluation to executors.
    Experimental feedback guides subsequent branch expansion,
    pruning, and the integration of promising implementations.
    We preserve its tree-based research mechanism and adapt
    the initialization, evaluation, and finalization procedures
    to each benchmark.
    We use the implementation available at
    \url{https://github.com/RUC-NLPIR/Arbor}.

    \item \textbf{CORAL}~\citep{qu2026coral}.
    CORAL enables decentralized collaboration among multiple
    long-running research agents. Each agent independently
    develops and evaluates candidate solutions while exchanging
    research insights and experimental results through shared
    persistent memory.
    We deploy four agents per run and retain the original
    asynchronous execution and collaboration mechanisms,
    replacing the task-specific grading interface with the
    corresponding benchmark evaluator.
    We use the implementation available at
    \url{https://github.com/Human-Agent-Society/CORAL}.

\end{itemize}

\begin{table*}[t]
\centering
\small
\setlength{\tabcolsep}{6pt}
\renewcommand{\arraystretch}{1.1}
\begin{tabular}{llcc}
\toprule
\textbf{Stage} & \textbf{Hyperparameter} & \textbf{TDC-ADMET} & \textbf{NatureBench Lite} \\
\midrule
\multirow{3}{*}{General}
 & Backbone LLM & DeepSeek-V4-Flash-0731 & DeepSeek-V4-Flash-0731 \\
 & Research budget $B$ & 240 min & 240 min \\
 & GPUs per task & 1 $\times$ RTX A6000 & 1 $\times$ RTX A6000 \\
\midrule
\multirow{6}{*}{Space Const.}
 & Stage budget & 30 min & 30 min \\
 & Subspaces $D$ & $2$ & $\{2, 3\}$ \\
 & Rollouts per subspace $R$ & 2 & 2 \\
 & Steps per rollout $m$ & 8 & 4 \\
 & Parallel rollout workers & 4 & 4--6 \\
 & Step time & 5 min & 5 min \\
\midrule
\multirow{7}{*}{Prog. Screening}
 & Stage budget & 150 min & 150 min \\
 & Clusters $K$ / Group size $N$ & 4 / 4 ($|\mathcal{X}_0| = 16$) & 3 / 4 ($|\mathcal{X}_0| = 12$) \\
 & Quotas $q_{\mathrm{intra}}$ / $|\mathcal{P}_{\mathrm{aux}}^\star|$ & 2 / 2 & 2 / 1 \\
 & Max intra / inter additions & 4 / 2 & 2 / 2 \\
 & Step time & 15 min & 22--35 min \\
 & Selector $\Phi$ time & 5 min & 5 min \\
 & Finalist quota $q_{\mathrm{inter}}$ & 4 & 4 \\
\midrule
\multirow{2}{*}{Collab. Refine.}
 & Stage budget & 60 min & 60 min \\
 & Agents & 4 & 4 \\
\bottomrule
\end{tabular}
\caption{Hyperparameter settings of GROVE on TDC-ADMET and NatureBench Lite.}
\label{tab:grove-hyperparams}
\end{table*}

\subsection{Details of Evaluation Protocol}
\label{app:protocol}

\subsubsection{General Setup}
All systems are evaluated under a shared 240-minute research budget per run, covering data analysis, coding, training, and iterative refinement. Official evaluations run in an isolated host-side service so private test labels and internal scoring scripts remain strictly inaccessible. Each submission records a frozen code snapshot, predictions, and timestamps; failed submissions receive no new score without overwriting prior valid results.

\subsubsection{TDC-ADMET Protocol}
\noindent\textbf{Splits and Intermediate Validation.}
Following~\citet{huang2021therapeutics}, each of the 22 tasks uses the official held-out test set $\mathcal{D}_{\mathrm{test}}$ and five train--validation splits $\{(\mathcal{D}_{\mathrm{train}}^{(s)}, \mathcal{D}_{\mathrm{valid}}^{(s)})\}_{s=1}^5$ with seeds $s \in \{1,\dots,5\}$. Agents access labeled train/validation splits and unlabeled test molecules, fitting one unified pipeline independently per seed without cross-seed label pooling. Each submission must pass automated integrity checks—complete, finite, ID-aligned predictions across all five seeds, with classification probabilities in $[0,1]$—before the host returns per-seed validation scores $V_s(c)$ and their mean $\overline{V}(c) = \frac{1}{5}\sum_{s=1}^5 V_s(c)$.

\noindent\textbf{Final Selection and Hidden-Test Evaluation.}
Upon completion, the final solution is selected solely by mean validation performance:
\begin{equation}
c^\star = \operatorname*{arg\,max}_{c \in \mathcal{C}_{\mathrm{valid}}}\; \delta_{\mathcal{M}}\, \overline{V}(c),
\end{equation}
where $\delta_{\mathcal{M}} = -1$ for MAE and $+1$ for Spearman, ROC-AUC, and PR-AUC. With $c^\star$ frozen, final seed-specific models may fit on $\mathcal{D}_{\mathrm{train}}^{(s)} \cup \mathcal{D}_{\mathrm{valid}}^{(s)}$ without further agent intervention and are scored once on $\mathcal{D}_{\mathrm{test}}$ across the five seeds.

\subsubsection{NatureBench Lite Protocol}
\noindent\textbf{Interactive Scoring and Relative Gain.}
On NatureBench Lite~\cite{wang2026naturebench}, agents may query the isolated task evaluator $\mathcal{E}_j$ multiple times during research. Because a task $j$ can span a set of evaluation instances $\mathcal{I}_j$ with diverse metrics, each candidate $c$ is scored by its relative gain over the published reference on each instance $i \in \mathcal{I}_j$ and averaged at the task level:
\begin{equation}
\begin{aligned}
g_{j,i}(c) &= d_{j,i}\,\frac{m_{j,i}(c) - r_{j,i}}{|r_{j,i}|}, \\  g_j(c) &= \frac{1}{|\mathcal{I}_j|}\sum_{i \in \mathcal{I}_j} g_{j,i}(c),
\end{aligned}
\end{equation}
where $m_{j,i}(c)$ is the primary metric achieved by $c$, $r_{j,i} \neq 0$ is the source-paper SOTA score, and $d_{j,i} \in \{+1, -1\}$ aligns higher values with better performance (missing or non-finite outputs receive $g_{j,i}(c) = -1$). Upon termination, the top submission across all stages, $c_j^\star = \arg\max_{c \in \mathcal{S}_j} g_j(c)$, advances to validity review.

\noindent\textbf{Scientific Validity Review.}
Following the official NatureBench rubric, we use DeepSeek-V4-Flash-0731 to audit the frozen code, artifacts, and attributed branch trajectory of $c_j^\star$ to rule out metadata target leakage, hardcoded answers, unauthorized file access, evaluator tampering, or task-constraint violations. Letting $v_j \in \{0, 1\}$ denote whether task $j \in \{1,\dots,J\}$ yields a scored submission passing validity review, its penalized score is $\hat{g}_j = g_j(c_j^\star)$ if $v_j = 1$ and $-1$ otherwise. Across all $J$ tasks, we report Completion Rate ($\mathrm{CR}$), median and mean relative gains ($\tilde{g}$ and $\bar{g}$), Match-SOTA rate ($\mathrm{M}$), and Surpass-SOTA rate ($\mathrm{S}$):
\begin{equation}
\begin{aligned}
\mathrm{CR} &= \frac{100}{J}\sum_{j=1}^J v_j, \\
\tilde{g} &= \operatorname{median}_{1 \le j \le J}(\hat{g}_j), \\
\bar{g} &= \frac{1}{J}\sum_{j=1}^J \hat{g}_j, \\
\mathrm{M} &= \frac{100}{J}\sum_{j=1}^J \mathbb{I}\big[v_j = 1 \land g_j(c_j^\star) \ge 0\big], \\
\mathrm{S} &= \frac{100}{J}\sum_{j=1}^J \mathbb{I}\big[v_j = 1 \land g_j(c_j^\star) > 0.1\big].
\label{eq:naturebench_metric}
\end{aligned}
\end{equation}

\subsection{Details of GROVE}
We implement GROVE on top of the Pi coding agent harness using DeepSeek-V4-Flash-0731 across all agent roles. Table~\ref{tab:grove-hyperparams} summarizes the full hyperparameter settings across both benchmarks.

\begin{table*}[!t]
\renewcommand\arraystretch{1.15}
\centering
\small
\setlength{\tabcolsep}{3pt}
\vspace{-10pt}
\resizebox{\linewidth}{!}{%
\begin{tabular}{ll|*{7}{>{\centering\arraybackslash}m{1.85cm}}}
\toprule
\rowcolor{TABLE_TITLE} & & \multicolumn{7}{c}{\textbf{Methods}} \\
\rowcolor{TABLE_TITLE} \multirow{-1.75}{*}{\textbf{Dataset}} & \multirow{-1.75}{*}{\textbf{Metric}} & \makecell{\textbf{Codex}$^{\dagger}$} & \makecell{\textbf{Codex}} & \makecell{\textbf{PI-Auto.}} & \textbf{AiScientist} & \textbf{Arbor} & \textbf{CORAL} & \textbf{GROVE} \\

\noalign{\vskip 3pt}
\rowcolor{TABLE_REGRE}
\multicolumn{9}{c}{\rule[-6pt]{0pt}{16pt}\textbf{Regression Tasks}} \\
\noalign{\vskip 3pt}

Caco2 & MAE $\downarrow$ & 0.283{\scriptsize$\pm$0.011} & \underline{0.279}{\scriptsize$\pm$0.003} & 0.290{\scriptsize$\pm$0.007} & \underline{0.279}{\scriptsize$\pm$0.015} & 0.325{\scriptsize$\pm$0.044} & 0.306{\scriptsize$\pm$0.050} & \cellcolor{TABLE_REGRE!80}\textbf{0.270}{\scriptsize$\pm$0.015} \\

Lipo. & MAE $\downarrow$ & 0.523{\scriptsize$\pm$0.108} & 0.507{\scriptsize$\pm$0.019} & 0.520{\scriptsize$\pm$0.016} & 0.521{\scriptsize$\pm$0.024} & 0.506{\scriptsize$\pm$0.018} & \underline{0.498}{\scriptsize$\pm$0.024} & \cellcolor{TABLE_REGRE!80}\textbf{0.430}{\scriptsize$\pm$0.019} \\

Sol. & MAE $\downarrow$ & \cellcolor{TABLE_REGRE!80}\textbf{0.729}{\scriptsize$\pm$0.026} & 0.738{\scriptsize$\pm$0.016} & \underline{0.735}{\scriptsize$\pm$0.008} & 0.746{\scriptsize$\pm$0.012} & 0.742{\scriptsize$\pm$0.010} & 0.736{\scriptsize$\pm$0.008} & \underline{0.735}{\scriptsize$\pm$0.007} \\

PPBR & MAE $\downarrow$ & \cellcolor{TABLE_REGRE!80}\textbf{7.164}{\scriptsize$\pm$0.095} & 8.006{\scriptsize$\pm$0.249} & 7.397{\scriptsize$\pm$0.140} & 7.415{\scriptsize$\pm$0.258} & 7.584{\scriptsize$\pm$0.303} & 7.390{\scriptsize$\pm$0.216} & \underline{7.386}{\scriptsize$\pm$0.101} \\

VDss & Spearman $\uparrow$ & \underline{0.698}{\scriptsize$\pm$0.006} & 0.692{\scriptsize$\pm$0.015} & 0.669{\scriptsize$\pm$0.055} & 0.695{\scriptsize$\pm$0.016} & 0.691{\scriptsize$\pm$0.013} & \underline{0.698}{\scriptsize$\pm$0.005} & \cellcolor{TABLE_REGRE!80}\textbf{0.709}{\scriptsize$\pm$0.014} \\

Half-life & Spearman $\uparrow$ & \underline{0.578}{\scriptsize$\pm$0.022} & 0.514{\scriptsize$\pm$0.020} & 0.558{\scriptsize$\pm$0.037} & 0.544{\scriptsize$\pm$0.020} & 0.554{\scriptsize$\pm$0.015} & 0.534{\scriptsize$\pm$0.012} & \cellcolor{TABLE_REGRE!80}\textbf{0.592}{\scriptsize$\pm$0.019} \\

CL Hep. & Spearman $\uparrow$ & 0.426{\scriptsize$\pm$0.016} & 0.444{\scriptsize$\pm$0.014} & 0.414{\scriptsize$\pm$0.016} & 0.429{\scriptsize$\pm$0.016} & \underline{0.446}{\scriptsize$\pm$0.026} & 0.437{\scriptsize$\pm$0.017} & \cellcolor{TABLE_REGRE!80}\textbf{0.450}{\scriptsize$\pm$0.016} \\

CL Micro. & Spearman $\uparrow$ & 0.588{\scriptsize$\pm$0.024} & 0.568{\scriptsize$\pm$0.009} & \underline{0.599}{\scriptsize$\pm$0.011} & 0.584{\scriptsize$\pm$0.018} & 0.594{\scriptsize$\pm$0.009} & 0.598{\scriptsize$\pm$0.002} & \cellcolor{TABLE_REGRE!80}\textbf{0.611}{\scriptsize$\pm$0.011} \\

LD50 & MAE $\downarrow$ & \cellcolor{TABLE_REGRE!80}\textbf{0.584}{\scriptsize$\pm$0.017} & 0.591{\scriptsize$\pm$0.009} & 0.602{\scriptsize$\pm$0.007} & 0.606{\scriptsize$\pm$0.020} & 0.603{\scriptsize$\pm$0.010} & 0.596{\scriptsize$\pm$0.016} & \underline{0.586}{\scriptsize$\pm$0.014} \\

\noalign{\vskip 3pt}
\rowcolor{TABLE_CLA}
\multicolumn{9}{c}{\rule[-6pt]{0pt}{16pt}\textbf{Classification Tasks}} \\
\noalign{\vskip 3pt}

HIA & ROC-AUC $\uparrow$ & 0.981{\scriptsize$\pm$0.009} & 0.972{\scriptsize$\pm$0.019} & 0.978{\scriptsize$\pm$0.003} & 0.982{\scriptsize$\pm$0.008} & \underline{0.984}{\scriptsize$\pm$0.002} & \underline{0.984}{\scriptsize$\pm$0.004} & \cellcolor{TABLE_CLA!80}\textbf{0.992}{\scriptsize$\pm$0.004} \\

Pgp & ROC-AUC $\uparrow$ & \cellcolor{TABLE_CLA!80}\textbf{0.937}{\scriptsize$\pm$0.005} & 0.922{\scriptsize$\pm$0.006} & 0.928{\scriptsize$\pm$0.002} & 0.924{\scriptsize$\pm$0.009} & 0.930{\scriptsize$\pm$0.006} & 0.927{\scriptsize$\pm$0.006} & \underline{0.931}{\scriptsize$\pm$0.003} \\

Bioav. & ROC-AUC $\uparrow$ & 0.685{\scriptsize$\pm$0.042} & 0.669{\scriptsize$\pm$0.035} & \underline{0.714}{\scriptsize$\pm$0.005} & 0.699{\scriptsize$\pm$0.034} & 0.684{\scriptsize$\pm$0.024} & 0.712{\scriptsize$\pm$0.008} & \cellcolor{TABLE_CLA!80}\textbf{0.728}{\scriptsize$\pm$0.016} \\

BBB & ROC-AUC $\uparrow$ & \underline{0.915}{\scriptsize$\pm$0.002} & 0.912{\scriptsize$\pm$0.003} & 0.914{\scriptsize$\pm$0.005} & 0.909{\scriptsize$\pm$0.011} & 0.911{\scriptsize$\pm$0.002} & 0.912{\scriptsize$\pm$0.005} & \cellcolor{TABLE_CLA!80}\textbf{0.919}{\scriptsize$\pm$0.005} \\

CYP2C9 Inh. & PR-AUC $\uparrow$ & \cellcolor{TABLE_CLA!80}\textbf{0.802}{\scriptsize$\pm$0.002} & 0.784{\scriptsize$\pm$0.008} & \underline{0.798}{\scriptsize$\pm$0.004} & 0.796{\scriptsize$\pm$0.001} & 0.793{\scriptsize$\pm$0.007} & 0.791{\scriptsize$\pm$0.010} & 0.789{\scriptsize$\pm$0.011} \\

CYP2D6 Inh. & PR-AUC $\uparrow$ & \underline{0.719}{\scriptsize$\pm$0.003} & 0.706{\scriptsize$\pm$0.009} & \underline{0.719}{\scriptsize$\pm$0.005} & 0.715{\scriptsize$\pm$0.007} & \underline{0.719}{\scriptsize$\pm$0.002} & \cellcolor{TABLE_CLA!80}\textbf{0.721}{\scriptsize$\pm$0.002} & 0.712{\scriptsize$\pm$0.010} \\

CYP3A4 Inh. & PR-AUC $\uparrow$ & \underline{0.884}{\scriptsize$\pm$0.002} & 0.883{\scriptsize$\pm$0.000} & 0.864{\scriptsize$\pm$0.027} & 0.880{\scriptsize$\pm$0.004} & 0.878{\scriptsize$\pm$0.004} & 0.881{\scriptsize$\pm$0.002} & \cellcolor{TABLE_CLA!80}\textbf{0.888}{\scriptsize$\pm$0.003} \\

CYP2C9 Sub. & PR-AUC $\uparrow$ & 0.384{\scriptsize$\pm$0.042} & 0.381{\scriptsize$\pm$0.016} & \underline{0.385}{\scriptsize$\pm$0.021} & 0.376{\scriptsize$\pm$0.040} & 0.335{\scriptsize$\pm$0.030} & 0.366{\scriptsize$\pm$0.026} & \cellcolor{TABLE_CLA!80}\textbf{0.391}{\scriptsize$\pm$0.010} \\

CYP2D6 Sub. & PR-AUC $\uparrow$ & \underline{0.706}{\scriptsize$\pm$0.006} & 0.680{\scriptsize$\pm$0.008} & 0.664{\scriptsize$\pm$0.017} & 0.660{\scriptsize$\pm$0.028} & 0.665{\scriptsize$\pm$0.029} & 0.703{\scriptsize$\pm$0.026} & \cellcolor{TABLE_CLA!80}\textbf{0.708}{\scriptsize$\pm$0.004} \\

CYP3A4 Sub. & ROC-AUC $\uparrow$ & 0.643{\scriptsize$\pm$0.021} & 0.653{\scriptsize$\pm$0.004} & 0.645{\scriptsize$\pm$0.013} & \underline{0.655}{\scriptsize$\pm$0.025} & \cellcolor{TABLE_CLA!80}\textbf{0.661}{\scriptsize$\pm$0.009} & 0.654{\scriptsize$\pm$0.025} & 0.646{\scriptsize$\pm$0.016} \\

hERG & ROC-AUC $\uparrow$ & 0.844{\scriptsize$\pm$0.009} & \underline{0.845}{\scriptsize$\pm$0.005} & 0.834{\scriptsize$\pm$0.016} & 0.844{\scriptsize$\pm$0.011} & 0.838{\scriptsize$\pm$0.006} & 0.841{\scriptsize$\pm$0.023} & \cellcolor{TABLE_CLA!80}\textbf{0.850}{\scriptsize$\pm$0.005} \\

AMES & ROC-AUC $\uparrow$ & \cellcolor{TABLE_CLA!80}\textbf{0.877}{\scriptsize$\pm$0.016} & 0.868{\scriptsize$\pm$0.010} & \underline{0.874}{\scriptsize$\pm$0.007} & 0.869{\scriptsize$\pm$0.006} & 0.872{\scriptsize$\pm$0.004} & 0.871{\scriptsize$\pm$0.016} & 0.869{\scriptsize$\pm$0.009} \\

DILI & ROC-AUC $\uparrow$ & \underline{0.925}{\scriptsize$\pm$0.018} & 0.922{\scriptsize$\pm$0.021} & 0.892{\scriptsize$\pm$0.030} & 0.919{\scriptsize$\pm$0.010} & 0.912{\scriptsize$\pm$0.011} & 0.907{\scriptsize$\pm$0.015} & \cellcolor{TABLE_CLA!80}\textbf{0.928}{\scriptsize$\pm$0.013} \\

\bottomrule
\end{tabular}%
}
\vspace{3pt}
\caption{Main results (mean $\pm$ std) on 22 TDC-ADMET tasks. All methods use {DeepSeek-V4-Flash-0731} except Codex$^{\dagger}$, which uses {GPT-5.6 Sol}. \textbf{Bold} with shading and \underline{underlined} denote the best and runner-up results among the compared methods, respectively.}
\label{tab:admet-comparison-details}
\end{table*}

\begin{table*}[!t]
\renewcommand\arraystretch{1.2}
\centering
\small
\setlength{\tabcolsep}{3pt}
\resizebox{\linewidth}{!}{%
\begin{tabular}{l|*{7}{>{\centering\arraybackslash}m{2.20cm}}}
\toprule
\rowcolor{TABLE_TITLE} & \multicolumn{7}{c}{\textbf{Methods}} \\
\rowcolor{TABLE_TITLE} \multirow{-1.75}{*}{\textbf{Dataset}} & \makecell{\textbf{Codex}$^{\dagger}$} & \makecell{\textbf{Codex}} & \makecell{\textbf{PI-Auto.}} & \textbf{AiScientist} & \textbf{Arbor} & \textbf{CORAL} & \textbf{GROVE} \\

\noalign{\vskip 3pt}

Spatial RNA Velocity & 0.3994{\scriptsize$\pm$1.2122} & \underline{0.7836}{\scriptsize$\pm$0.9047} & 0.7096{\scriptsize$\pm$0.7594} & $-$0.0770{\scriptsize$\pm$0.8763} & 0.0710{\scriptsize$\pm$1.1717} & $-$0.3100{\scriptsize$\pm$1.1951} & \cellcolor{TABLE_NATURE!80}\textbf{1.1204}{\scriptsize$\pm$0.4388} \\

Disease Variant Effects & 0.2707{\scriptsize$\pm$0.2122} & \cellcolor{TABLE_NATURE!80}\textbf{0.4277}{\scriptsize$\pm$0.0387} & 0.2885{\scriptsize$\pm$0.1749} & 0.2526{\scriptsize$\pm$0.2505} & $-$0.2931{\scriptsize$\pm$0.6737} & 0.3156{\scriptsize$\pm$0.0976} & \underline{0.3894}{\scriptsize$\pm$0.0779} \\

Microbiome-to-Metabolome & 0.0025{\scriptsize$\pm$0.8695} & \cellcolor{TABLE_NATURE!80}\textbf{0.3681}{\scriptsize$\pm$0.0600} & $-$0.3277{\scriptsize$\pm$0.5874} & $-$0.6912{\scriptsize$\pm$0.5349} & $-$0.1836{\scriptsize$\pm$0.7070} & 0.0666{\scriptsize$\pm$0.0348} & \underline{0.2304}{\scriptsize$\pm$0.0256} \\

Protein Variant Effects & 0.1130{\scriptsize$\pm$0.0055} & \cellcolor{TABLE_NATURE!80}\textbf{0.1277}{\scriptsize$\pm$0.0151} & $-$0.6306{\scriptsize$\pm$0.6399} & 0.1171{\scriptsize$\pm$0.0034} & 0.1113{\scriptsize$\pm$0.0047} & 0.1190{\scriptsize$\pm$0.0051} & \underline{0.1203}{\scriptsize$\pm$0.0044} \\

Lasso Peptides & $-$0.2714{\scriptsize$\pm$0.6310} & \underline{0.0411}{\scriptsize$\pm$0.0036} & $-$0.3023{\scriptsize$\pm$0.6046} & 0.0398{\scriptsize$\pm$0.0324} & $-$1.0000{\scriptsize$\pm$0.0000} & $-$1.0000{\scriptsize$\pm$0.0000} & \cellcolor{TABLE_NATURE!80}\textbf{0.0744}{\scriptsize$\pm$0.0102} \\

Diffusion OOD Detection & $-$0.1400{\scriptsize$\pm$0.7609} & $-$0.0587{\scriptsize$\pm$0.8161} & $-$0.0847{\scriptsize$\pm$0.7954} & 0.3259{\scriptsize$\pm$0.1599} & $-$0.5202{\scriptsize$\pm$0.8310} & \cellcolor{TABLE_NATURE!80}\textbf{0.4972}{\scriptsize$\pm$0.0379} & \underline{0.4606}{\scriptsize$\pm$0.0733} \\

Zeolite Binding & $-$0.1563{\scriptsize$\pm$0.7309} & 0.2378{\scriptsize$\pm$0.0337} & 0.2058{\scriptsize$\pm$0.0909} & \underline{0.2464}{\scriptsize$\pm$0.0172} & $-$0.1780{\scriptsize$\pm$0.7119} & \cellcolor{TABLE_NATURE!80}\textbf{0.2506}{\scriptsize$\pm$0.0111} & 0.2145{\scriptsize$\pm$0.0312} \\

Point Cloud Clustering & $-$0.3349{\scriptsize$\pm$0.5760} & $-$0.6654{\scriptsize$\pm$0.5795} & $-$0.2941{\scriptsize$\pm$0.6159} & $-$0.2289{\scriptsize$\pm$0.6692} & $-$0.2048{\scriptsize$\pm$0.6985} & \cellcolor{TABLE_NATURE!80}\textbf{0.3052}{\scriptsize$\pm$0.0072} & \underline{0.1587}{\scriptsize$\pm$0.0124} \\

Molecular Properties & \cellcolor{TABLE_NATURE!80}\textbf{0.0523}{\scriptsize$\pm$0.0235} & \underline{0.0414}{\scriptsize$\pm$0.0654} & $-$0.0386{\scriptsize$\pm$0.0086} & $-$0.0289{\scriptsize$\pm$0.0726} & $-$0.3657{\scriptsize$\pm$0.5511} & $-$0.3201{\scriptsize$\pm$0.5892} & $-$0.0104{\scriptsize$\pm$0.0530} \\

Counterfactual Prediction & 0.0221{\scriptsize$\pm$0.0026} & 0.0204{\scriptsize$\pm$0.0008} & \cellcolor{TABLE_NATURE!80}\textbf{0.0231}{\scriptsize$\pm$0.0001} & 0.0209{\scriptsize$\pm$0.0018} & 0.0139{\scriptsize$\pm$0.0101} & 0.0220{\scriptsize$\pm$0.0012} & \underline{0.0223}{\scriptsize$\pm$0.0029} \\

\bottomrule
\end{tabular}%
}
\vspace{3pt}
\caption{NatureBench Lite results (mean $\pm$ std over three independent runs). Invalid or unscored results receive $g=-1$ and count as incomplete. All methods use DeepSeek-V4-Flash-0731 except Codex$^{\dagger}$, which uses GPT-5.6 Sol. Shaded \textbf{bold} and \underline{underlined} means rank first and second in each row, including ties.}
\label{tab:naturebench-details}
\end{table*}

\section{Detailed Results}
\label{app:detailed-results}

\noindent\textbf{Stability on TDC-ADMET.}
Table~\ref{tab:admet-comparison-details} reports the full mean and standard deviation across three independent runs on all 22 TDC-ADMET tasks. Beyond achieving the best mean performance on 14 tasks and placing top-two on 18, GROVE maintains consistently low run-to-run variance across both regression and classification benchmarks. 

\noindent\textbf{Cross-Domain Generalization on NatureBench Lite.}
Table~\ref{tab:naturebench-details} reports the per-task relative performance gains over three runs across all 10 NatureBench Lite tasks. Following~\citet{fu2026evidence}, across $R=3$ independent runs, we compute the five metrics in Eq.~\ref{eq:naturebench_metric} over all $J=10$ tasks within each run before averaging across runs. While certain baselines achieve strong scores on isolated workloads, they exhibit brittle cross-domain transfer: repeated execution or validity failures drag multi-run averages below zero with high variance on certain tasks—such as Arbor and CORAL failing all runs on \textit{Lasso Peptides}, or Codex and Codex$^{\dagger}$ averaging $-0.6654$ and $-0.3349$ on \textit{Point Cloud Clustering}. In contrast, GROVE is the only system to maintain a 100.0\% completion rate across all 30 runs without a single failure. Across the 10 tasks, GROVE ranks first on two, places top-two on eight, achieves non-negative mean gain on nine, and exceeds published SOTA by over 10\% on seven.

\begin{figure}[!t]
    \centering
    \includegraphics[width=\linewidth]{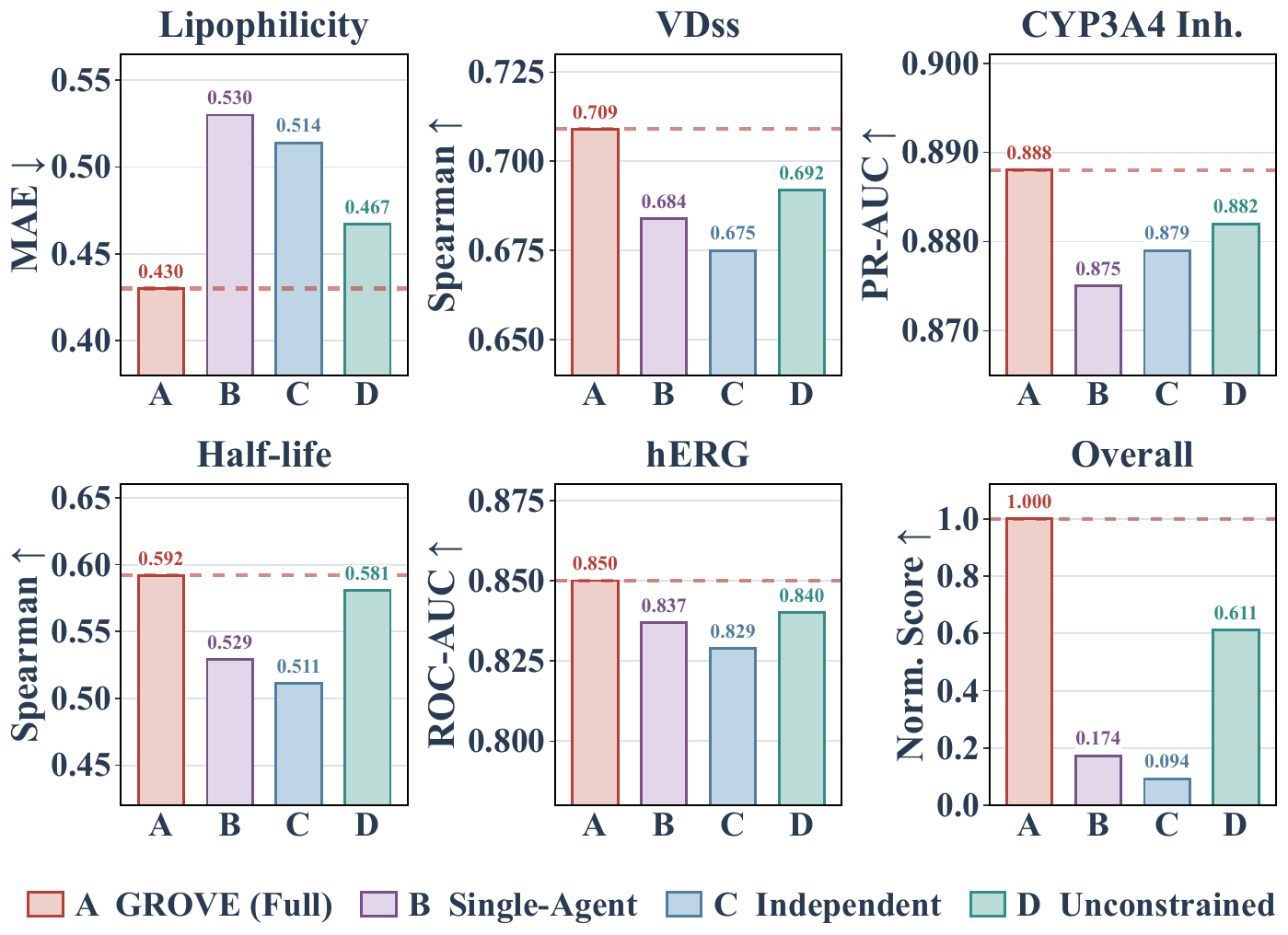}
    \caption{Ablation of collaborative refinement strategies across five representative TDC-ADMET tasks and their min-max normalized overall score. Dashed lines denote the performance of GROVE.}
\label{fig:collab_ablation}
\end{figure}

\begin{figure}[!t]
    \centering
    \includegraphics[width=\linewidth]{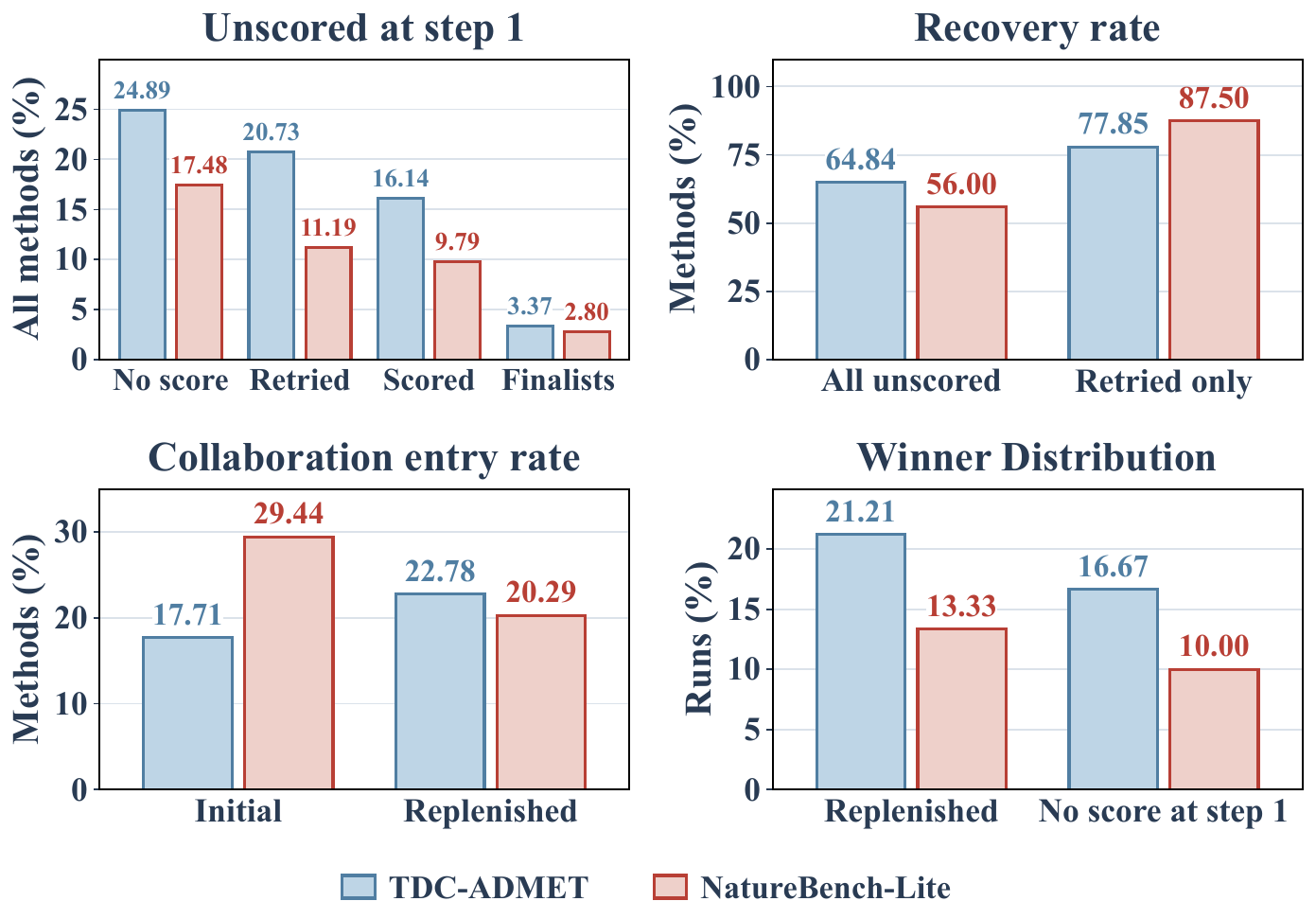}
    \caption{Method recovery and replenishment across TDC-ADMET and NatureBench-Lite tasks in GROVE. \textbf{Top}: Execution outcomes and recovery rates of methods that initially received no score. \textbf{Bottom}: Collaboration entry rates of initial versus replenished candidates, and win shares of replenished or initially unscored candidates across 66 TDC-ADMET and 30 NatureBench Lite runs (3 independent runs per task).}
\label{fig:branch_metrics}
\end{figure}

\section{Further Analysis}
\subsection{Analysis of Collaborative Refinement}
\label{app:ablation}
From the same screened finalists $\mathcal{P}_{\text{inter}}^{\star}$, Figure~\ref{fig:collab_ablation} compares \textbf{A} {GROVE (Full)} against \textbf{B} {Single-Agent}, which refines $\mathcal{P}_{\text{inter}}^*$ via one agent, \textbf{C} {Independent}, which runs isolated parallel agents, and \textbf{D} {Unconstrained}, which coordinates communicating agents without preserving starting mechanisms.

\noindent\textbf{Collaborative refinement benefits from both cross-direction knowledge sharing and mechanism preservation.}
Merely parallelizing isolated agents (\textbf{C}) yields inconsistent changes over \textbf{B}, dropping the overall normalized score from $0.174$ to $0.094$. Enabling cross-agent communication (\textbf{D}) consistently outperforms both \textbf{B} and \textbf{C} across all five tasks ($0.611$ overall), while preserving starting mechanisms in \textbf{A}  further improves performance to add a $2.83\%$ average gain over \textbf{D}.

\subsection{Screening and Replenishment}
\label{sec:screening_replenishment}
Figure~\ref{fig:branch_metrics} summarizes the execution histories of all candidate methods across 22 TDC-ADMET tasks and 10 NatureBench Lite tasks. The \textbf{top-left} panel tracks candidates unscored at step 1 across four nested subsets: \emph{No score} initially unscored candidates, \emph{Retried} candidates granted continuation, \emph{Scored} candidates that subsequently obtain valid scores, and \emph{Finalists} advancing to collaborative refinement.
The \textbf{top-right} panel reports recovery rates as the share of \emph{Scored} candidates relative to either all unscored or only retried candidates.
The \textbf{bottom-left} panel compares the proportions of initial and screening-replenished candidates that enter collaborative refinement.
The \textbf{bottom-right} panel shows the percentage of tasks won by replenished or initially unscored candidates.

\noindent\textbf{\ding{168} Selective continuation effectively rescues initially unscored candidates.}
Candidates unscored at step 1 account for 24.89\% and 17.48\% of all methods on TDC-ADMET and NatureBench Lite, yet 64.84\% and 56.00\% of them eventually obtain valid scores—rising to 77.85\% and 87.50\% for those granted retry opportunities, with 3.37\% and 2.80\% of all methods advancing to collaborative refinement. Granting additional execution steps is therefore well justified, as most early failures reflect recoverable implementation issues rather than flawed method designs.

\noindent\textbf{\ding{169} Replenishment introduces competitive
candidates throughout screening.}
Replenished candidates advance to collaborative refinement at rates of 22.78\% on TDC-ADMET and 20.29\% on NatureBench Lite, surpassing initial candidates on TDC-ADMET at 17.71\% and remaining comparable on NatureBench Lite at 29.44\%.

\noindent\textbf{\ding{170} Exploring beyond the initial candidate space yields final winning solutions.}
Replenished candidates ultimately secure the winning solution on 21.21\% of TDC-ADMET runs and 13.33\% of NatureBench Lite runs, confirming that execution feedback uncovers high-performing method families missed by initial priors.

\noindent\textbf{\ding{171} Deferred pruning prevents the premature loss of top-performing solutions.}
Candidates unscored in their first step account for 16.67\% and 10.00\% of final run winners across the two benchmarks—top solutions that strict first-step pruning would discard, yet progressive screening successfully retains.

\begin{figure}[!t]
    \centering
    \includegraphics[width=\linewidth]{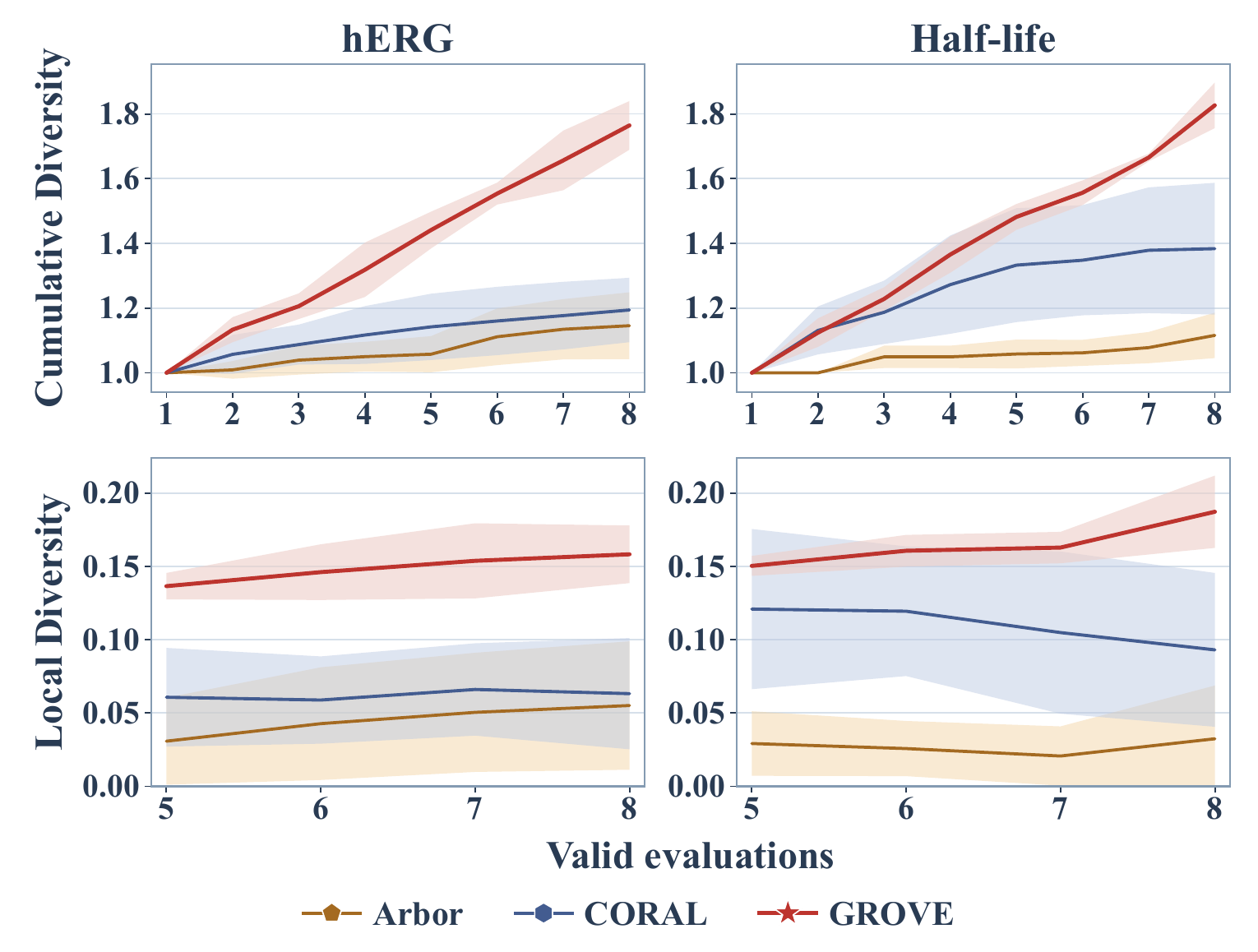}
    \caption{Method-space diversity over the first $k=8$ valid evaluations on \textit{hERG} and \textit{Half-life} across runs.}
\label{fig:line_aligned}
\end{figure}

\subsection{Details of Research Diversity}
\label{app:diversity_details}

\noindent\textbf{Method Distance.}
While Appendix~\ref{app:pilot-coral} characterizes high-level
method similarity through representation and
backbone families, Figure~~\ref{fig:grove_lines} examines concrete
implementations evaluated throughout the research
process.
We therefore extend the method encoding to four
semantic attributes
$\mathcal{F}=\{r,b,o,a\}$, corresponding to input
representation ($r$), learner/backbone ($b$),
training objective ($o$), and aggregation
strategy ($a$).

For each valid evaluated method $m_i$, we extract
canonical component descriptions from execution
logs and code snapshots, excluding performance
scores and task-specific metadata.
Each component $c$ is encoded using a frozen
\texttt{all-MiniLM-L6-v2} encoder into an
$\ell_2$-normalized embedding
$\hat{E}(c)\in\mathbb{R}^{384}$.
For an attribute $f\in\mathcal{F}$ containing
multiple components $\mathcal{M}_{i,f}$, we
mean-pool their embeddings and normalize the
resulting vector:
\begin{equation}
\mathbf{z}_{i,f}
=
\frac{
\sum_{c\in\mathcal{M}_{i,f}}\hat{E}(c)
}{
\left\|
\sum_{c\in\mathcal{M}_{i,f}}\hat{E}(c)
\right\|_2
}.
\end{equation}

We compute method similarity by averaging
attribute-wise cosine similarities,
$s(m_i,m_j)=
\frac{1}{|\mathcal{F}|}
\sum_{f\in\mathcal{F}}
\mathbf{z}_{i,f}^{\top}\mathbf{z}_{j,f}$,
and convert it into a bounded distance
$d(m_i,m_j)=(1-s(m_i,m_j))/2\in[0,1]$.
This formulation accommodates composite pipelines
and captures implementation-level differences
without requiring mutually exclusive method
categories.

\noindent\textbf{Cumulative and Local Diversity.}
Given the ordered sequence of $N_r$ valid evaluations $(m_1, \dots, m_{N_r})$ in run $r$, \emph{cumulative diversity} measures novel coverage up to step $k$:
\begin{equation}
\begin{aligned}
C_r(k) &= \sum_{i=1}^{k} \delta_i, \\
\delta_i &= \begin{cases}
1, & i = 1, \\
\min_{j < i} d(m_i, m_j), & i > 1,
\end{cases}
\end{aligned}
\end{equation}
with $C_r(0) = 0$. Complementarily, \emph{local diversity} measures short-horizon dispersion over the $w=5$ most recent valid evaluations ($k \ge 5$):
\begin{equation}
L_r(k) = \frac{2}{w(w-1)} \sum_{k-w+1 \le i < j \le k} d(m_i, m_j).
\end{equation}
Whereas $C_r(k)$ reflects sustained exploration of new regions, $L_r(k)$ indicates whether active search has concentrated on homogeneous variants.

\noindent\textbf{Normalization and Aggregation.}
Evaluation $k$ maps to normalized progress $p_{r,k} = (k / N_r) \times 100\%$, treated as a step function $k_r(p) = \lfloor p N_r \rfloor$ for $p \in [0, 1]$. Curves in Figure~\ref{fig:grove_lines} show the cross-run mean $\mu_D(p)$ with $\pm 1$ sample standard deviation bands (clipped at $0$), plotting local diversity once runs form a complete five-evaluation window.

\noindent\textbf{Sensitivity Checks.}
Because normalized progress does not equate to raw evaluation throughput, we verify our findings under three controls:
\begin{itemize}[leftmargin=*]
    \item \textbf{Matched evaluation counts.} Figure~\ref{fig:line_aligned} tracks step-by-step trajectories over $k=1,\dots,8$ across runs with $N_r \ge 8$: GROVE's cumulative diversity climbs steeper from the outset to reach $1.76$ and $1.83$ at $k=8$ (vs.\ $1.19$ and $1.38$ for CORAL; $1.15$ and $1.12$ for Arbor), while maintaining consistently higher local diversity across $k=5,\dots,8$ ($0.158$ and $0.187$ at $k=8$ vs.\ $\le 0.0931$ for both baselines), with this gap widening further at larger $k$.
    \item \textbf{Matched run counts.} Exhaustively enumerating all without-replacement baseline run subsets matching GROVE's run count per task at $k=8$, even the highest-diversity subset of CORAL (up to $1.30$ and $1.64$ cumulative; $0.092$ and $0.149$ local) or Arbor remains strictly below GROVE across every metric.
    \item \textbf{Attribute sensitivity.} Reverting to the two-attribute similarity in Appendix~\ref{app:pilot-coral} preserves the exact system ranking across all tasks and metrics (e.g., at $k=8$, GROVE reaches $2.53$ and $2.58$ cumulative diversity vs.\ $1.39$ and $1.59$ for CORAL), confirming that the two added dimensions do not artificially drive GROVE's advantage.
\end{itemize}

\noindent\textbf{Stage Transition and Consolidation.}
Across GROVE runs, collaborative refinement begins after $68.2\%$--$84.6\%$ of valid evaluations ($S_r / N_r$, averaging $75.6\%$ on \textit{hERG} and $72.7\%$ on \textit{Half-life}). To avoid sliding-window overlap across the stage boundary, we compare the final five valid evaluations of screening against the final five of collaboration within each run. Local diversity drops consistently ($0.165 \to 0.069$ on \textit{hERG}; $0.171 \to 0.067$ on \textit{Half-life}), aligning with GROVE's goal of preserving diverse candidates during screening before consolidating insights during refinement.
\subsection{Additional Search Trajectories}
\label{app:trajectories}

\begin{figure*}[!t]
    \centering
    \includegraphics[width=\linewidth]{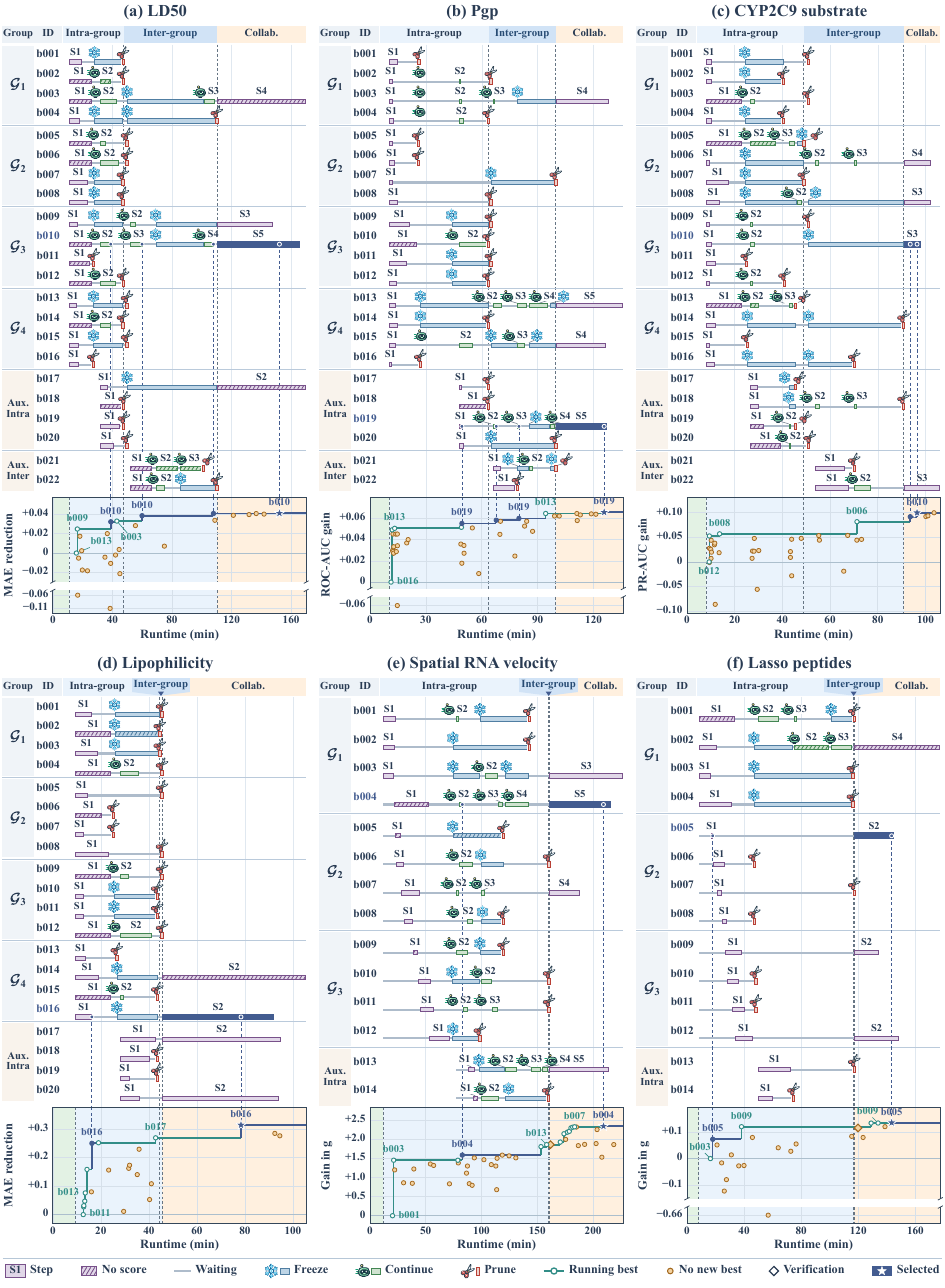}
    \caption{Search trajectories of GROVE on
    four TDC-ADMET tasks (a--d) and two
    NatureBench Lite tasks (e--f).
    Each panel shows all executed methods
    and their scored attempts within a single
    run. Performance gains are measured relative
    to the first scored attempt, with the sign
    reversed for MAE. Step curves track the
    running best, and stars indicate selected
    submissions. Triangles in (d--f) mark the
    brief inter-group screening stages.}
\label{fig:grove-phase}
\end{figure*}

Figure~\ref{fig:grove-phase} presents
six illustrative runs spanning TDC-ADMET and
NatureBench Lite. The trajectories reveal
multiple paths to final selection. On LD50 and
Spatial RNA Velocity, the eventual winners
recover from unscored first steps. On Pgp, a
replenished candidate undergoes five execution
steps before securing the final selection.
Meanwhile, on CYP2C9 Substrate, a candidate
frozen across two inter-group screening rounds
subsequently takes the lead during collaborative
refinement. These cases illustrate how GROVE
accommodates candidates with different
development trajectories.

\section{The Use of Large Language Models}

This work employs large language models for writing assistance and manuscript refinement.

\end{document}